\documentclass[10pt,twocolumn,letterpaper]{article}

\usepackage[pagenumbers]{cvpr} %

\providecommand*{\paperparts}{both} %
\newif\ifsupplementary \supplementarytrue   %
\newif\ifmainpaper \mainpapertrue           %
\def\partsmain{main}\def\partssupp{supp}
\ifx\paperparts\partsmain \supplementaryfalse \fi
\ifx\paperparts\partssupp \mainpaperfalse \fi
\usepackage{atbegshi}
\newif\ifdroppages \droppagesfalse
\AtBeginShipout{\ifdroppages\AtBeginShipoutDiscard\fi}
\makeatletter
\long\def\parts@immediate@write#1#2#3{\begingroup#2\let\protect\@unexpandable@protect
  \edef\reserved@a{\immediate\write#1{#3}}\reserved@a\endgroup}
\newcommand{\dropmainpages}{\global\let\parts@protected@write\protected@write
  \global\droppagestrue\global\let\protected@write\parts@immediate@write}
\newcommand{\keeppages}{\global\droppagesfalse\global\let\protected@write\parts@protected@write}
\makeatother

\usepackage{booktabs}
\usepackage{graphicx}
\usepackage{multirow} %
\usepackage{array}    %
\usepackage{colortbl} %
\usepackage{placeins} %
\usepackage{enumitem}
\usepackage{tikz}
\usetikzlibrary{arrows.meta,shadows,fit,calc,backgrounds,positioning}

\usepackage{microtype}

\definecolor{cvprblue}{rgb}{0.21,0.49,0.74}
\usepackage[pagebackref,breaklinks,colorlinks,allcolors=cvprblue]{hyperref}

\def\confName{CVPR}
\def\confYear{2027}

\title{Atosek: Visual-Inertial Tracking of Anonymous LED\\Constellations with Sub-Centimeter Accuracy}

\author{Nikita Karpuks\textsuperscript{1}\footnotemark[1] \qquad Mateo de Mayo\textsuperscript{1,2}\footnotemark[1] \qquad Daniel Cremers\textsuperscript{1,2}\\
\textsuperscript{1}Technical University of Munich \qquad \textsuperscript{2}Munich Center for Machine Learning\\
{\tt\small \{nikita.karpuks, mateo.demayo, cremers\}@tum.de}
}

\newread\imgstream
\immediate\openin\imgstream=imagedata.in
\makeatletter
\def\new@kvginclip#1{}
\def\new@kvgintrim#1{}
\let\old@kvginclip\KV@Gin@clip
\let\old@kvgintrim\KV@Gin@trim
\let\oldincludegraphics\includegraphics
\providecommand{\includegraphics}{}
\renewcommand{\includegraphics}[2][]{%
  \immediate\read\imgstream to \src
  \immediate\read\imgstream to \removecrop
  \ifnum\removecrop=1
      \let\KV@Gin@clip\new@kvginclip
      \let\KV@Gin@trim\new@kvgintrim
  \fi
  \oldincludegraphics[#1]{\src}%
  \let\KV@Gin@clip\old@kvginclip
  \let\KV@Gin@trim\old@kvgintrim}
\makeatother

\begin{document}
\ifmainpaper\else\dropmainpages\fi
\twocolumn[{%
\renewcommand\twocolumn[1][]{#1}%
\maketitle
\vspace{-1em}
\begin{center}
    \centering
    \includegraphics[width=\textwidth]{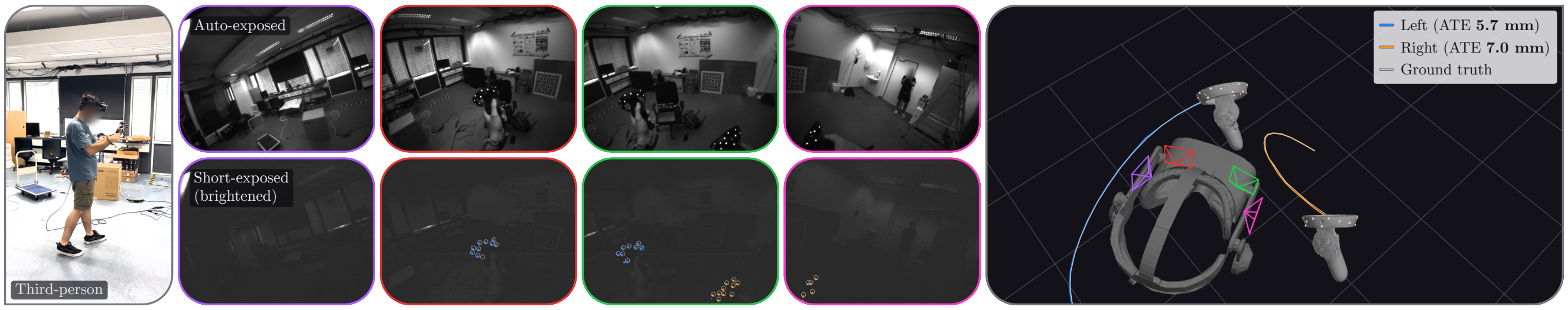}
    \captionof{figure}{\textbf{Atosek} tracks two controllers with LED constellations, held by an operator wearing a 4-camera headset (left). The cameras provide head-tracking frames (middle, top) and short-exposure frames that show the bright LEDs for which we search for correspondences (middle, bottom). We then produce poses with a few millimeters of error for each controller, compared against OptiTrack ground truth (right).}
    \label{fig:teaser}
\end{center}
\vspace{1em}
}]
{\renewcommand{\thefootnote}{\fnsymbol{footnote}}\footnotetext[1]{Equal contribution.}}

\begin{abstract}
Sub-centimeter device tracking enables precise spatial input for extended reality (XR), robotics, and other applications. Tracking constellations of active LEDs with head-mounted cameras offers a low-cost solution, but establishing correspondences between anonymous LED observations remains challenging under occlusion, motion blur, and bright distractors. We present Atosek, a visual-inertial tracker for rigid LED constellations that avoids general blind PnP by pruning P3P hypotheses early, jointly refining poses across cameras, and using IMU data to guide correspondence search and reject implausible poses. We also introduce a dataset featuring two LED controller constellations observed by four headset cameras, synchronized IMU measurements, precise calibration, and motion-capture ground truth. Atosek achieves median errors of 4.3\,mm and 1.05$^\circ$ with 93\% recall and a mean processing time of 15.9\,ms. Ablations show that its components reduce the 95th-percentile position error from 85\,cm to 1.1\,cm.
\end{abstract}

\section{Introduction}
\label{sec:intro}

Vision sensors are fundamental for implementing perception stacks across many industries~\cite{lavalleVirtualRealityEmerging2024a}, and enable spatial computing~\cite{delmericoSpatialComputingIntuitive2022}.
A fundamental problem to tackle in perception is the ability to track entities in space. While some applications allow for relatively relaxed error tolerances, other tasks require tracking errors of at most a few millimeters. Applications such as computer-aided or operated surgical instruments~\cite{iqbalSemiAutomaticInfraredCalibration2022,gsaxnerInsideOutInstrumentTracking2021,kunzInfraredMarkerTracking2020}, biomechanical equipment~\cite{topleyComparisonCurrentlyAvailable2020}, indoor drones \cite{faesslerMonocularPoseEstimation2014,censiLowlatencyLocalizationActive2013a,ozturkTinyCVIOConstellationAidedVisualInertial2026}, stylus tooling~\cite{wuDodecaPenAccurate6DoF2017}, among other examples exist in fields like XR and robotics.

Camera-based tracking of active LEDs (light-emitting diode) constellations are an inexpensive way to achieve this, yet only few works in the computer vision literature explore this setup (e.g. \cite{faesslerMonocularPoseEstimation2014,pandeyEfficient6DoFTracking2018a,iqbalSemiAutomaticInfraredCalibration2022,ebmerRealtime6DoFPose2024}). As a challenging, yet general enough instance of this problem, we focus on a standard VR setup as shown in \cref{fig:devices}, using the cameras of the headset and the two LED marker constellations from the left- and right-hand controllers. An IMU (inertial measurement unit) is present in the headset, and each controller. We process IMU and camera data, which includes tracking frames for head tracking and low-exposure frames for constellation tracking as shown in \cref{fig:teaser}. An OptiTrack rig with 16 cameras records the pose of the headset and controllers, providing dense, millimeter-accurate ground truth. We make the dataset available, which is, to the best of our knowledge, the first dataset of this kind.

In this setup, the 3D marker placements of the controllers are known a priori, and a pose can be estimated once a minimal amount of LEDs are observed by the cameras. However, there is no direct way to identify the markers from the low-exposure image pixels. This gives rise to the correspondence-free label of the problem, and poses the main challenge since the search space for the 2D-to-3D matching is large. Furthermore, pose prediction is affected by marker occlusions, motion blur, and other bright elements in the scene.

We present Atosek, a visual-inertial method that tracks rigid LED constellations without known correspondences. It estimates the 6-DoF pose of an object with a marker constellation, given the 3D constellation layout, calibrated cameras, and IMU on the tracked object. We combine a robust blob detector, a geometry-guided correspondence search that rejects wrong hypotheses early, a multi-camera pose refinement step, with the IMU guiding the search, rejecting implausible poses and allowing for short occlusions.

In summary, our contributions are:

\begin{itemize}
    \item Atosek, a novel visual-inertial marker constellation tracking method that achieves sub-centimeter accuracy (5.2\,mm mean position error, 4.3\,mm median).
    \item A public implementation of the method, potentially enabling future researchers to build on top of the high accuracy estimates of the setup.
    \item A first of its kind, carefully calibrated dataset for constellation-based tracking, recorded in the context of VR, with challenging hand motions and outliers.
    \item A thorough benchmark and ablation analyzing the behavior and components of the method.
\end{itemize}

Atosek achieves median errors of 4.3\,mm in position and 1.05$^\circ$ in orientation. Because it assumes nothing beyond a rigid body with known LED positions, the method translates from VR to other tracking applications. Code and dataset will be publicly released.

\section{Related Work}
\label{sec:related}

\noindent\textbf{Tracking hand-held objects in XR.}
Virtual and augmented reality (VR/AR) has long combined optical, inertial and other sensors~\cite{welchMotionTrackingNo2002}, and HiBall~\cite{welchHighPerformanceWideAreaOptical2001,welchSCAATIncrementalTracking1997} avoided correspondence by flashing one LED at a time. Consumer VR controllers today carry LEDs observed by the headset cameras, with a similar problem setup as ours~\cite{melimIncreasingFidelityConstellationtracked2019} but without scientific literature studying such algorithms. Black-box studies of consumer trackers exist~\cite{borgesHTCViveAnalysis2018b,holzwarthComparingAccuracyPrecision2021b,monicaEvaluationOculusRift2022a,banaszczykHowAccuratePositioning2024} and they report errors from a few millimeters to about two centimeters, but they focus on the accuracy of the head tracking rather than controller tracking. Pandey~\etal~\cite{pandeyEfficient6DoFTracking2018a} detect an LED-free controller in headset images (33.5\,mm mean keypoint error) and take its orientation from its IMU. Other systems track styluses~\cite{bubnikLightChisel6DOF2015,wuDodecaPenAccurate6DoF2017,balajiRetroSphereSelfContainedPassive2022} and, with a HoloLens, surgical instruments and robot programming devices~\cite{kunzInfraredMarkerTracking2020,gsaxnerInsideOutInstrumentTracking2021,martin-gomezSTTARSurgicalTool2024,puljiz2022insideout}, using retro-reflective markers at arm's length.

\noindent\textbf{Marker constellations.}
Many trackers give each marker an identity, at the cost of extra hardware, special cameras or multi-frame decoding. LEDs blink codes~\cite{naimarkEncodedLEDSystem2005,bonillaliceaOpticalCommunicationbasedIdentification2025} or frequencies seen by event cameras~\cite{tofighiEventBasedOpticalMarker2026,censiLowlatencyLocalizationActive2013a,ebmerRealtime6DoFPose2024,bauersfeldMonocularEventCameraMotion2025}, and fiducials print the identity~\cite{olsonAprilTagRobustFlexible2011a}. Anonymous markers are triangulated by static cameras before being matched in 3D in iotracker~\cite{pintaric2007affordable} achieving an accuracy of $\pm0.5$\,cm and in motion capture, which labels hand~\cite{hanOnlineOpticalMarkerbased2018} and body~\cite{ghorbaniSOMASolvingOptical2021,panRoMoRobustSolver2024} markers. Closest to our setting, Breitenmoser~\etal~\cite{breitenmoserMonocularVisionbasedSystem2011} and Faessler~\etal~\cite{faesslerMonocularPoseEstimation2014} track ground robots and quadrotors carrying a few anonymous LEDs with one camera, using a combinatorial P3P search at start-up and prediction-based matching afterwards, and LED boards also serve as landmarks for drone odometry~\cite{ozturkTinyCVIOConstellationAidedVisualInertial2026}. These systems see a handful of LEDs with few distractors, Atosek deals with 32 LEDs on two occluding objects seen by head-worn cameras in a room with distractors.

\noindent\textbf{Pose with unknown correspondences.}
Blind PnP estimates pose without 2D-3D correspondences, by alternating soft assignment with pose updates~\cite{davidSoftPOSITSimultaneousPose2004a,dementhonModelbasedObjectPose1995}, with pose priors~\cite{moreno-noguerPosePriorsSimultaneously2008}, by global branch-and-bound~\cite{campbellGloballyOptimalInlierSet2017,campbellAlignmentSpheresGloballyOptimal2019}, or with learned correspondences~\cite{liuLearning2D3DCorrespondences2020,campbellSolvingBlindPerspectivenPoint2020}. These methods target generic point sets, while our small, nearly symmetric layout makes mirrored poses and poses on the other controller reproject as well as the correct one. Atosek replaces a generic solver with the structure of the problem. A rotation prior reduces the points a minimal solver needs, to two with a known vertical direction~\cite{kukelovaClosedFormSolutionsMinimal2011} or two LEDs with known tilt and height~\cite{yuanHeightconstrained2pointMinimal2026}. Our constrained search takes the full rotation from the IMU prediction.

\noindent\textbf{Inertial sensing on the tracked object.}
In visual-inertial odometry~\cite{qinVINSMonoRobustVersatile2018a,usenkoBasaltVisualInertialMapping2020}, the IMU moves with the camera, not with the object. Xia and Pei~\cite{xiaExtendedPreintegrationRelative2023} preintegrate the IMUs of an observing and an observed platform and demonstrate it on a VR controller with detected marks, and HOOV~\cite{streliHOOVHandOutOfView2023} tracks a hand with a wrist IMU after it leaves the headset's view (7.7\,cm mean error). In Atosek, the controller IMU serves the association problem. It initializes the correspondence search and rejects poses that contradict the motion, and we measure how long it remains a useful signal.

\noindent\textbf{Datasets.}
Egocentric datasets pair headset cameras with external ground truth for hands and objects~\cite{banerjeeHOT3DHandObject2025a}, bodies~\cite{zhaoEgoBody3MEgocentricBody2025} or the headset~\cite{demayoMonadoSLAMDataset2025}. To the best of our knowledge, only Pandey~\etal~\cite{pandeyEfficient6DoFTracking2018a} have controller tracking ground-truth, but the controller is marker-free and the method has a mean absolute error of 33.5\,mm.

\section{Method}
\label{sec:methodology}

\begin{figure*}[t]
    \centering
    \includegraphics[width=\textwidth]{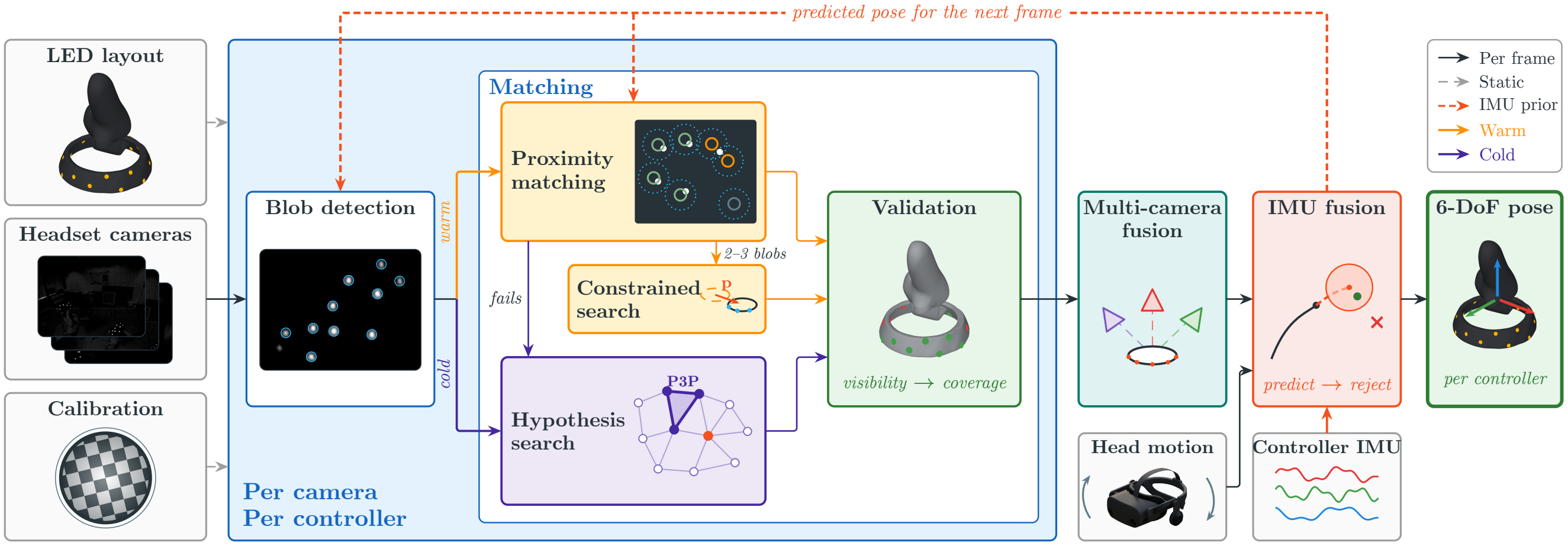}
    \caption{\textbf{Method overview.} For each camera and controller, detected blobs are matched to the controller's LED layout. With an IMU prior (\textcolor[HTML]{FF8F00}{\textit{warm}}), proximity matching locks blobs near the predicted LEDs and switches to a translation-only constrained search when every camera sees at most three blobs. Without a usable prior (\textcolor[HTML]{4527A0}{\textit{cold}}), a P3P search over a neighbour graph of LEDs initializes tracking. Validation checks every candidate against the LEDs that should be visible and the blobs they must explain. Accepted poses from all cameras are jointly refined, then the controller's IMU rejects candidates that contradict the measured motion and \textcolor[HTML]{F4511E}{predicts the next pose} (dashed).}
    \label{fig:architecture}
\end{figure*}

All LEDs look alike, so the main difficulty is to find which blob belongs to which LED. Atosek reduces this search using visibility, local constellation geometry and an IMU prediction (\cref{fig:architecture}). We describe the complete pipeline below. Details and thresholds are in \cref{supp:method-details}.

\subsection{Problem and Visibility}
\label{subsec:problem}
\label{subsec:visibility}
A rigid object carries an IMU and $N$ LEDs with known positions $\mathbf{x}_j\in\mathbb{R}^3$ and emission directions $\mathbf{n}_j\in\mathbb{S}^2$. Given $C$ calibrated headset cameras with projections $\pi_c$ incorporating extrinsics and fisheye distortion~\cite{kannalaGenericCameraModel2006a}, we estimate its headset-relative pose $T=(R,\mathbf{p})\in SE(3)$ in every frame. Short-exposure images yield blobs $\mathcal{B}_c=\{\mathbf{b}_i\}_{i=1}^{n}$, $\mathbf{b}_i\in\mathbb{R}^2$, from the LEDs and other bright spots such as lamps and reflections. We seek a partial matching between blobs and LEDs and a pose that minimize the reprojection error, with penalties for unmatched blobs and visible LEDs. Once correspondences are fixed, the pose follows from PnP~\cite{lepetitEPnPAccurateSolution2009,terzakisConsistentlyFastGlobally2020}. But a mirrored pose, or one fitted to the other controller, can reproject just as well, so a small error alone does not show that a pose is correct.

Visibility rules out many such poses. An LED must have positive camera depth, project inside the image, emit towards the camera within a cone of half-angle $\theta$, and have an unobstructed camera ray. A few geometric primitives approximate the controller mesh cheaply enough to test every surviving hypothesis, including occlusion by the other controller. Near emission and occlusion boundaries, prediction-based matching uses soft visibility scores to tolerate pose uncertainty.

\subsection{Blob Detection}
\label{subsec:blob-detection}
\begin{figure}[b]
    \centering
    \includegraphics[width=\columnwidth]{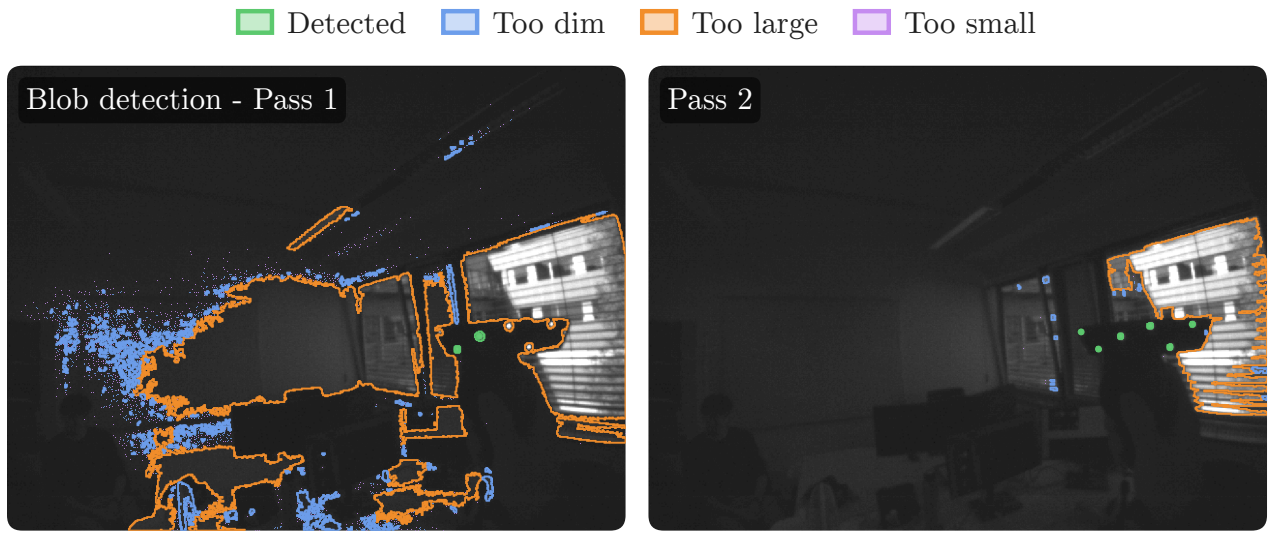}
    \caption{\textbf{Two-pass thresholding} on a camera image (brightened) with a window. On the left, the permissive first pass merges the glow of the LEDs and the window into \textcolor[HTML]{F28E2B}{large regions} (rejected as too large) and keeps only two LEDs. On the right, the second pass, with thresholds set relative to the first pass's blobs, \textcolor[HTML]{5CC96E}{keeps six LEDs}.}
    \label{fig:blob-detection}
\end{figure}

\begin{figure}[t]
    \centering
    \includegraphics[width=\columnwidth]{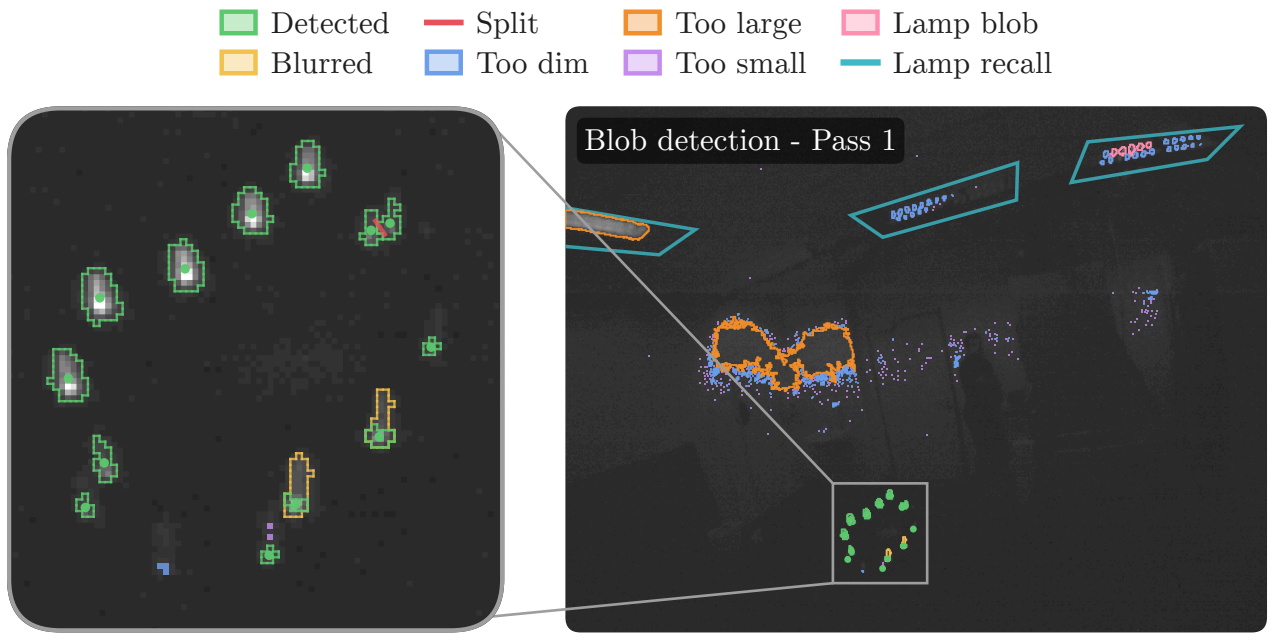}
    \caption{\textbf{Blob detection} in \emph{Walk Hard}, controller enlarged $5.3\times$ (left) and full image (right, brightened). \textcolor[HTML]{F2C14E}{Motion streaks} are trimmed to their bright heads, merged LEDs \textcolor[HTML]{E8505B}{split} (divider), \textcolor[HTML]{F28E2B}{large regions} rejected, and \textcolor[HTML]{3CBAC6}{scene lamps} masked. Outlines and dots mark \textcolor[HTML]{5CC96E}{detected blobs} and their centroids. Only the first pass ran, since the second would not be stricter.}
    \label{fig:blob-features}
\end{figure}

Distance-dependent brightness, blur and bright surroundings defeat fixed thresholding. We retain connected components above a noise floor with a bright peak, plausible area and sufficient circularity $4\pi A/P^2$. A permissive first pass estimates dim-LED brightness from a low percentile of component intensities, and a stricter second pass with thresholds relative to it isolates bright cores and separates merged glows (\cref{fig:blob-detection}). When the images of two neighboring LEDs merge into one blob, it is split at a sufficiently deep intensity valley between its two peaks. Elongated, single-peaked, asymmetric motion streaks are trimmed to their bright heads before shape filtering (\cref{fig:blob-features}).

Ceiling lamps can pass all these tests, but their elements lie in regularly spaced rows, which an LED ring does not form. We remove blobs in such rows, but keep any blob where the last prediction expects an LED, and remember the lamp regions in room coordinates using the headset pose, so that a lamp stays masked even when only a few of its elements are visible. With a prior, detection runs only in small windows around the predicted LEDs, which saves computation.

\subsection{Hypothesis Search without a Prior}
\label{subsec:bruteforce}
Without a usable prior (\emph{cold} tracking), exhaustive P3P~\cite{xiao-shangaoCompleteSolutionClassification2003} requires $\binom{N}{3}\binom{n}{3}3!$ hypotheses, $3.6\times10^6$ for $N=32$ LEDs and $n=10$ blobs in one image. Following geometric hypothesize-and-verify~\cite{faesslerMonocularPoseEstimation2014}, we exploit that jointly visible LEDs are nearby and face similar directions. Each anchor LED has $L$ compatible nearest neighbors, and each anchor blob has $B$ nearest blobs. Pairing anchors and two neighbors in either order reduces the search to
\begin{equation}
 H=Nn\cdot2\binom{L}{2}\binom{B}{2},
 \label{eq:hgraph}
\end{equation}
or $6Nn\approx1.9\times10^3$ for $L=2$, $B=3$. A second graph connects neighbors within and across the ring's two rows to handle their interleaving in edge-on views.

\begin{figure}[t]
    \centering
    \includegraphics[width=\columnwidth]{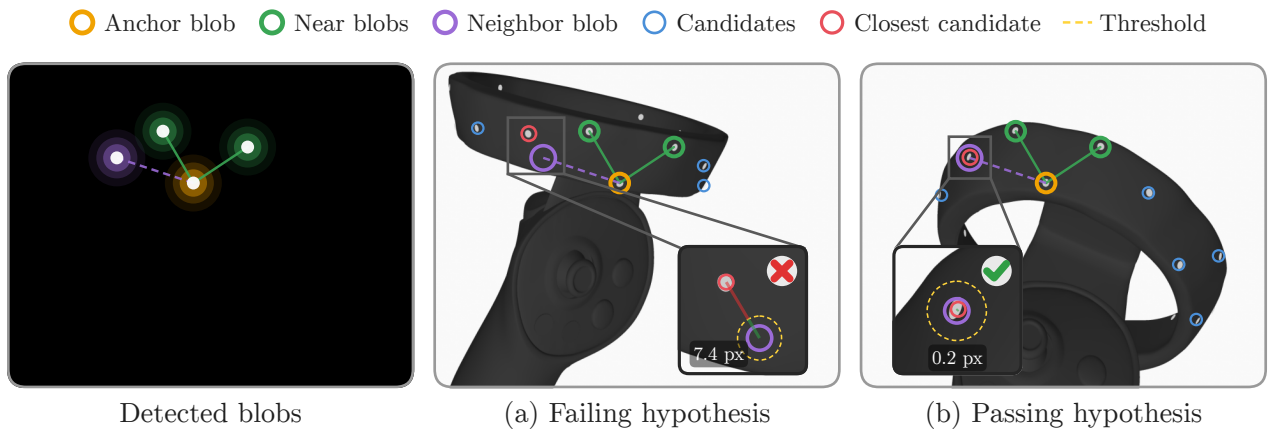}
    \caption{\textbf{P3P rejection.} Matching the \textcolor[HTML]{F0A202}{anchor blob} and \textcolor[HTML]{3AA655}{two nearby blobs} to neighboring LEDs yields two poses explaining the same three observations. A \textcolor[HTML]{9B6BD6}{fourth blob} is checked against the \textcolor[HTML]{E8505B}{closest} projected marker. In (a), the 7.4\,px distance exceeds the 2.5\,px threshold, rejecting the hypothesis. In (b), the 0.2\,px distance passes this initial check.}
    \label{fig:hypothesis}
\end{figure}

Each P3P hypothesis yields up to four poses. Increasingly costly checks require positive depth and arm's-reach distance, a nearby projected verification LED among the anchors' next neighbors (\cref{fig:hypothesis}), and camera-facing anchor LEDs, rejecting mirrored solutions early. Survivors receive a minimum-distance Hungarian assignment~\cite{kuhnHungarianMethodAssignment1955} between all visible LEDs and blobs, and distant pairs are dropped. PnP~\cite{terzakisConsistentlyFastGlobally2020} within RANSAC~\cite{fischlerRandomSampleConsensus1987} refines the pose, visibility is rechecked, and nearby unmatched pairs are added before validation. Search alternates both graphs in progressively deeper tiers. A tier producing a strong pose is completed before stopping, since the correct pose may follow a strong mirrored candidate.

\subsection{Tracking with a Prior}
\label{subsec:proximity}
An IMU-predicted pose $\hat T$ usually makes correspondence local (\emph{warm} tracking). Each predicted visible LED collects blobs inside a radius growing with speed, proximity and prediction uncertainty. Unique, unshared candidates are locked. Contested assignments, including unmatched LEDs, are enumerated best-first by summed pixel distance. Each assignment is scored by the mean reprojection error of a PnP refinement on the locked and assigned pairs, plus a pixel penalty per unmatched contested LED, and the best ones are refined with RANSAC. Once one camera resolves the pose, Hungarian matching transfers correspondences to the others.

When every camera sees at most three blobs, too few for proximity matching, the accurate short-term gyro rotation $\hat R$ still makes the translation recoverable. For unit blob bearing $\mathbf{f}_i$ and headset-to-camera extrinsics $(R_c,\mathbf{t}_c)$, each pair gives two independent linear constraints,
\begin{equation}
 [\mathbf{f}_i]_\times R_c\mathbf{p}
 =-[\mathbf{f}_i]_\times(R_c\hat R\mathbf{x}_j+\mathbf{t}_c).
 \label{eq:constrained}
\end{equation}
The pairs of all cameras are solved together by least squares, keeping the predicted depth when they do not constrain it. Every pair must reproject closely, and with three or more pairs each must also be predicted by the others, so that a single wrong pair is found and dropped. Rotation information thus reduces the minimal problem~\cite{kukelovaClosedFormSolutionsMinimal2011}. If this or proximity matching fails, the full image is searched again with cold search, and constrained search with only two pairs is the last resort. A pose far from the prediction also triggers cold search.

\subsection{Validation and Multi-Camera Fusion}
\label{subsec:validation}
Low reprojection error alone cannot validate a minimal fit. We also require enough inliers and high coverage, the weighted $F_1$ score of matched-blob precision and visible-LED recall. LEDs seen at a grazing angle, which are often too dim to detect, and blobs near the image border, where the fisheye calibration is least accurate, receive lower weights. A pose with a much smaller error and more inliers is strong and lets the search skip its remaining candidates. Each accepted pose carries a confidence $\kappa_c\in[0,1]$, the product of coverage, an error term and a redundancy term that grows with the inliers beyond the minimal three.

Partly overlapping cameras provide complementary evidence. Starting from the most confident pose, we jointly refine the accepted correspondences $\mathcal{M}_c$ of all cameras:
\begin{equation}
 T^\star=\operatorname*{arg\,min}_{T\in SE(3)}
 \sum_c\sum_{(i,j)\in\mathcal{M}_c}
 \rho_\delta\!\left(\frac{\kappa_c}{\sqrt{|\mathcal{M}_c|}}
 \|\pi_c(T\mathbf{x}_j)-\mathbf{b}_i\|\right).
 \label{eq:fusion}
\end{equation}
The Huber loss limits the influence of bad pairs, and the normalization makes a camera's influence depend on its confidence rather than its LED count. If joint reprojection deteriorates clearly, we retain the most confident camera's pose. Across controllers, coincident poses, shared blobs or inconsistent mutual occlusion cause the weaker pose to be dropped.

\subsection{Inertial Prediction and Rejection}
\label{subsec:imu-fusion}
The object's IMU keeps tracking through short occlusions and detects visually convincing identity swaps. Trapezoidal gyroscope integration propagates the last accepted orientation, and double accelerometer integration propagates the position from a velocity estimated on recent vision poses. Predictions account for headset motion, supplied by head tracking in a deployed system and by motion capture in our headset-relative evaluation.

Vision candidates must agree with the predicted motion. For position, the bound is $\|\mathbf{p}-\hat{\mathbf{p}}\|\le c_0+k_v\|\mathbf{v}\|+v_{\max}s$, where $s$ is the time since the last accepted pose and $v_{\max}$ a plausible hand speed. An analogous rotation bound grows with the gyro rate. The constants are fitted to recorded motion so that genuine motion passes with high probability. This rejects candidates in 4.1\% of controller frames, 99.2\% of them wrong ($>20$\,mm or $>5^\circ$). All IMU aid together reduces wrong poses from 4.6\% to 1.5\% (\cref{tab:ablation-metrics}). Without an IMU, a weaker check uses the last vision pose. After a loss, a weak reacquisition requires confirmation by the next frame and the gyroscope, and one landing on the other controller's previous position is flagged as a possible swap.

During visual gaps, prediction is reported within separate position and rotation budgets that shrink with recent peak acceleration and gyro rate. This reflects the drift we measured (\cref{fig:imu-drift}). The median rotation error remains below $2.5^\circ$ at 1\,s, whereas the position error exceeds 100\,mm after roughly 100\,ms of fast or 400\,ms of calm motion. Exhausting the budget returns the search to cold tracking.

\section{Dataset}
\label{sec:dataset}

\begin{figure}[t]
    \centering
    \includegraphics[width=0.95\columnwidth]{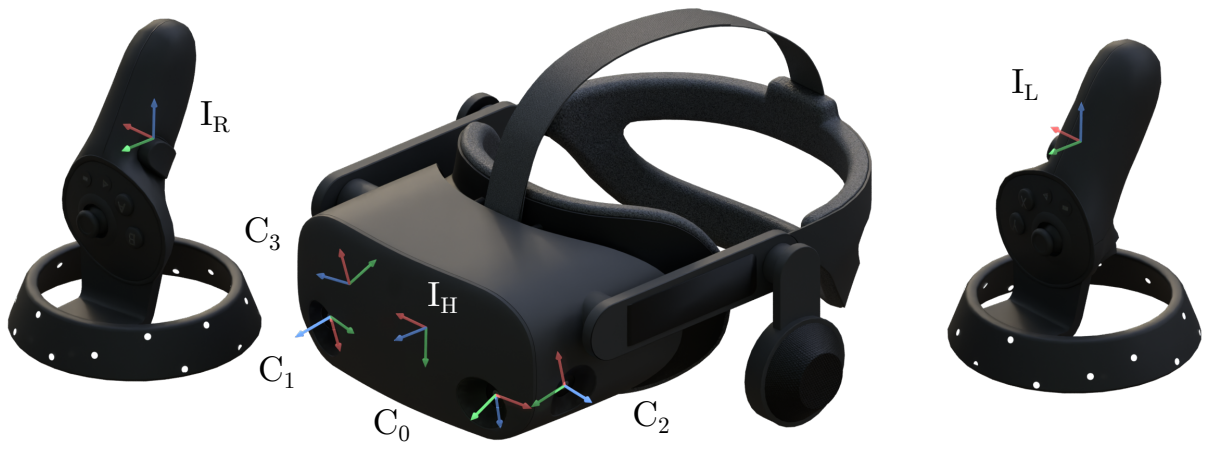}
    \caption{The headset has front ($C_0$, $C_1$) and side ($C_2$, $C_3$) cameras, and an IMU $I_H$ while controllers have an IMU each ($I_L$, $I_R$).}
    \label{fig:devices}
\end{figure}

We record an HP Reverb~G2 headset and its two controllers (\cref{fig:devices}) with Monado~\cite{demayoMonadoSLAMDataset2025}. The headset has four time-synchronized global-shutter monochrome fisheye cameras ($640\times480$). Each camera runs at 90 Hz, 1 of every 3 frames uses auto exposure for head tracking, and the remaining 2 are low-exposure for controller tracking. The headset IMU is stored at 250 Hz, and each controller's IMU at 200 Hz. Each controller has 32 LEDs on a ring with a known layout.

For ground-truth, a 16-camera OptiTrack system tracks marker bodies on the headset and both controllers at 120\,Hz, and the controller LEDs emit visible light and do not disturb it. \Cref{fig:setup} shows the recording setup. Cameras were calibrated with a multi-camera extension of Basalt~\cite{usenkoBasaltVisualInertialMapping2020} (0.196\,px mean reprojection error), and each IMU was aligned with its marker body in space and time with MoCap2GT~\cite{shuMoCap2GTHighPrecisionGround2026}. The rigid transform from each controller's LED frame to its marker body was fitted to synchronized high-confidence vision and motion-capture poses. A controller clock drift of 2.5\,ms per minute was fitted and cross-validated (\cref{supp:dataset}). Frames in which a marker body cannot be resolved have no ground truth. Ground truth is each controller's pose in the headset frame, where an application consumes it.

We provide eight sequences, with $\sim$84k frames of four cameras ($\sim$335k). We combine two headset motions \textit{static} and \textit{walk}, in four conditions, namely \textit{dark}, \textit{easy}, \textit{medium} and \textit{hard}, with \textit{dark} being the easiest baseline with the lamps in the room turned off and the others progressively adding more challenging motions. Hands reach 8\,m/s and 3500$^\circ$/s, and 12 ceiling lamps survive the short exposure to confuse the tracking. Three camera and three camera-IMU calibration sequences complete the dataset. We release images, calibrations, raw and post-processed IMU, timestamps, and ground-truth data with controller visibility data per frame. The calibration process is documented and the dataset is in a format that follows and extends ASL EuRoC~\cite{burriEuRoCMicroAerial2016a}. Similar to EuRoC, the dataset focuses on validation, not training, being the only dataset for this type of problem.

\section{Evaluation}
\label{sec:evaluation}

Atosek achieves sub-centimeter mean position error for both controllers in every sequence, including those where the headset and both hands move. The largest gains come from suppressing large correspondence errors, while additional cameras make accurate poses available over more of the motion.

\begin{table*}[tb]
    \centering
    \footnotesize
    \caption{\textbf{Accuracy.} Mean position error stays below one centimeter for both controllers in every sequence. Each cell gives left/right controller values against OptiTrack ground truth. Position and orientation errors are measured without trajectory alignment, with outliers counted separately.}
    \label{tab:accuracy}
    \setlength{\tabcolsep}{4pt}
\resizebox{\textwidth}{!}{%
  \begin{tabular}{l|c|cc|cccc|cccc}
    \toprule
    \multirow{2}{*}[-2.5pt]{\textbf{Dataset}} & \multirow{2}{*}[-3.5pt]{\shortstack{\textbf{Recall}\\\textbf{{[\%]}}}} & \multirow{2}{*}[-3.5pt]{\shortstack{\textbf{ATE}\\\textbf{{[mm]}}}} & \multirow{2}{*}[-3.5pt]{\shortstack{\textbf{Reproj.}\\\textbf{{[px]}}}} & \multicolumn{4}{c|}{\textbf{Position Error [mm]}} & \multicolumn{4}{c}{\textbf{Orientation Error [$^\circ$]}} \\
    \cmidrule(lr){5-8} \cmidrule(lr){9-12}
         &  &  &  & MAE & $P_{50}$ & $P_{95}$ & Outl. & MAE & $P_{50}$ & $P_{95}$ & Outl. \\
    \midrule
    Static Dark & 96.4/97.9 & 3.0/4.0 & 0.4/0.5 & 2.9/4.7 & 2.5/4.3 & 6.1/8.6 & 0.2/0.3 & 1.09/0.76 & 0.92/0.67 & 2.30/1.56 & 0.4/0.0 \\
    Walk Dark & 95.3/95.3 & 3.9/6.4 & 0.6/0.6 & 3.6/5.0 & 3.2/4.2 & 7.1/10.8 & 0.1/1.0 & 1.13/1.08 & 1.01/0.95 & 2.31/2.26 & 0.2/0.2 \\
    Static Easy & 94.0/94.3 & 3.6/5.7 & 0.5/0.6 & 3.6/5.9 & 3.2/5.2 & 7.4/11.8 & 0.2/0.9 & 1.07/1.06 & 0.92/0.90 & 2.27/2.27 & 0.3/0.3 \\
    Walk Easy & 93.7/95.0 & 5.7/7.0 & 0.7/0.7 & 4.7/5.8 & 3.7/4.7 & 11.4/13.2 & 1.0/1.7 & 1.17/1.24 & 1.00/1.09 & 2.47/2.47 & 0.4/0.4 \\
    Static Medium & 93.2/94.3 & 4.8/5.5 & 0.6/0.7 & 3.9/5.1 & 3.2/4.5 & 8.5/10.1 & 0.6/0.8 & 1.34/1.03 & 1.18/0.91 & 2.66/2.12 & 0.4/0.1 \\
    Walk Medium & 91.7/90.6 & 6.3/7.6 & 0.8/0.8 & 5.4/6.4 & 4.5/5.3 & 11.7/13.9 & 0.7/1.7 & 1.23/1.27 & 1.11/1.13 & 2.49/2.51 & 0.1/0.3 \\
    Static Hard & 89.6/87.0 & 6.4/7.6 & 0.9/1.0 & 4.9/6.6 & 4.0/5.5 & 10.8/14.0 & 1.3/1.8 & 1.45/1.40 & 1.26/1.20 & 3.02/2.99 & 0.6/1.0 \\
    Walk Hard & 82.4/80.1 & 8.9/11.5 & 1.0/1.2 & 6.6/9.4 & 5.0/7.4 & 16.1/22.9 & 2.7/6.8 & 1.64/1.97 & 1.37/1.52 & 3.49/4.84 & 1.5/4.8 \\
    \midrule
    \textbf{Weighted mean} & \textbf{92.8} & \textbf{6.0} & \textbf{0.7} & \textbf{5.2} & \textbf{4.3} & \textbf{11.3} & \textbf{1.3} & \textbf{1.22} & \textbf{1.05} & \textbf{2.57} & \textbf{0.6} \\
    \bottomrule
  \end{tabular}%
}
\\
\scriptsize
\vspace{0.5em}
\textit{%
\quad\textbf{Recall}~share of trackable frames with a vision pose (\cref{tab:visibility})\quad
\quad\textbf{ATE}~position RMSE after $SE(3)$ alignment
\quad\textbf{Reproj.}~Mean LED reprojection error
\quad\textbf{MAE,} $\boldsymbol{P_k:}$~mean and $k$-th percentiles of absolute errors
\quad\textbf{Outl. [\%]}~Frames with position error above 20\,mm / orientation error above 5$^\circ$
\quad\textbf{Weighted mean}~per-sequence, per-controller statistics weighted by frame count. Recall pooled over trackable frames}
\end{table*}

\paragraph{Evaluation protocol.}
We evaluate all eight sequences against OptiTrack in the headset frame. Position error is the Euclidean distance and orientation error the angle of the relative rotation, without trajectory alignment. We include every reported pose with valid ground truth, including IMU predictions during visual gaps. ATE separately measures position RMSE after $SE(3)$ alignment. Aggregate error statistics in \cref{tab:accuracy,tab:ablation-compact} are averages of the per-sequence, per-controller statistics weighted by frame count, including medians and percentiles. Recall measures vision-pose availability under the visibility protocol of \cref{tab:visibility} and is pooled over trackable frames.

Motion capture supplies headset motion for prediction and lamp masking, while controller ground-truth poses are never supplied during tracking. This isolates headset-relative accuracy given accurate head motion. Room-relative poses also inherit SLAM localization error. Our experiment using an external SLAM system~\cite{santucciRootSLAMSquareRoot2026b} (\cref{supp:accuracy-abs}) shows controller trajectory errors closely following headset errors, which better SLAM can reduce. Incorrect headset motion can still affect prediction and masking.

\begin{figure*}[tb]
    \centering
    \includegraphics[width=\textwidth]{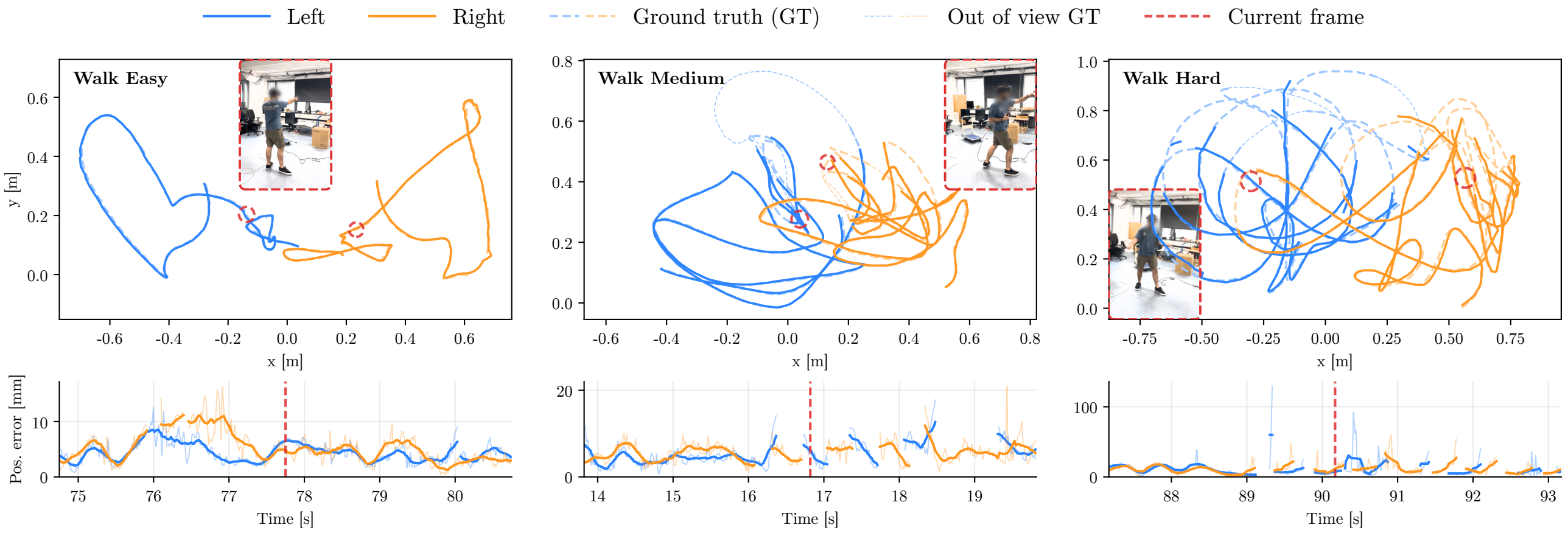}
    \caption{\textbf{Trajectories} over 6\,s excerpts of Walk Easy, Walk Medium, and Walk Hard. Atosek follows the controller motion closely where tracking is maintained, while the harder sequences expose tracking gaps and error peaks. Thin ground-truth curves mark out-of-view segments under the visibility protocol of \cref{tab:visibility}. Gaps indicate missing estimates. Faint error curves show per-frame values and bold curves a centred 0.2\,s moving average within each tracked segment. Dashed outlines mark the instant shown in the synchronized third-person view.}
    \label{fig:trajectories}
\end{figure*}

\paragraph{Sub-centimeter tracking during walking.}
Across the dataset, Atosek reaches weighted mean errors of 5.2\,mm and 1.22$^\circ$ with 92.8\% recall (\cref{tab:accuracy}). In Walk Easy and Walk Medium, the per-controller median position errors remain between 3.7 and 5.3\,mm while the headset and both controllers move in a lit room. Walk Easy also retains 93.7--95.0\% recall, essentially matching Static Easy. Known LED geometry therefore supports precise relative tracking even with a moving observer, anonymous observations, and bright distractors in the room.

Hard motion exposes the remaining failures. Every sequence except Walk Hard keeps both controllers' position $P_{95}$ at or below 14\,mm. In Walk Hard, the right controller still has a median error of 7.4\,mm, but its $P_{95}$ reaches 22.9\,mm and recall falls to 80.1\%. The trajectories in \cref{fig:trajectories} show accurate segments interrupted by tracking gaps and occasional large errors. These failures motivate the correspondence checks examined next.

\begin{table}[t]
    \centering
    \footnotesize
    \caption{\textbf{Incremental ablation.} Components are added in a fixed order, with vision first and IMU aid last. Gains are not independently attributable. The full system reduces the weighted position $P_{95}$ by a factor of 75. \emph{Outl.} is the pooled share of reported poses with position error above 20\,mm or orientation error above 5$^\circ$.}
    \label{tab:ablation-compact}
    \setlength{\tabcolsep}{3.5pt}
\resizebox{\columnwidth}{!}{%
  \begin{tabular}{l|cc|cc|c|c}
    \toprule
     & \multicolumn{2}{c|}{\textbf{Position [mm]}} & \multicolumn{2}{c|}{\textbf{Orientation [$^\circ$]}} & \textbf{Inl.\ rec.} & \textbf{Outl.} \\
    \textbf{System} & $P_{50}$ & $P_{95}$ & $P_{50}$ & $P_{95}$ & \textbf{[\%]} & \textbf{[\%]} \\
    \midrule
    Baseline & 7.8 & 849.8 & 2.39 & 110.42 & 82.5 & 21.4 \\
    + False-blob rejection & 4.6 & 238.2 & 1.15 & 47.63 & 82.6 & 10.7 \\
    + Blob refinement$^*$ & 4.7 & 310.3 & 1.20 & 60.82 & 81.3 & 12.8 \\
    + Pose validation & 4.4 & 182.8 & 1.11 & 37.87 & 85.6 & 7.8 \\
    + Constrained search & 4.4 & 178.0 & 1.11 & 36.73 & 86.5 & 7.5 \\
    + Outlier rejection & 4.3 & 46.7 & 1.07 & 11.27 & 88.8 & 4.6 \\
    + Multi-camera & 4.3 & 37.0 & 1.09 & 11.13 & 88.9 & 4.6 \\
    \textbf{+ IMU aid (full)} & \textbf{4.3} & \textbf{11.3} & \textbf{1.05} & \textbf{2.57} & \textbf{92.1} & \textbf{1.5} \\
    \bottomrule
  \end{tabular}%
}
\\
\scriptsize
\vspace{0.5em}
\textit{%
\quad\textbf{Inl.\ rec.:}~recall of \cref{tab:visibility} but counting only non-outlier poses.\\
\quad$^*$~Retained for bright backgrounds. In the example outside the dataset in \cref{fig:blob-detection}, the second pass retains six LEDs instead of two.}
\end{table}

\paragraph{Choice of baseline.}
Consumer trackers are proprietary, and the closest published anonymous-LED trackers use one camera~\cite{breitenmoserMonocularVisionbasedSystem2011,faesslerMonocularPoseEstimation2014}. We know of no tracker in the literature for anonymous controller constellations observed by multiple head-worn cameras. Generic blind PnP requires integration into a detector and temporal tracker, and global solvers report runtimes of seconds on published benchmarks~\cite{campbellSolvingBlindPerspectivenPoint2020}. Our baseline follows prior LED trackers' combinatorial P3P initialization and prediction-based matching~\cite{faesslerMonocularPoseEstimation2014}, providing a controlled starting point for the incremental ablation.

\paragraph{The median hides correspondence failures.}
The baseline's median position error in \cref{tab:ablation-compact} averages just 7.8\,mm, yet more than one in five reported poses is an outlier and its position $P_{95}$ reaches 849.8\,mm. It uses blob detection by threshold and area, exhaustive correspondence search, proximity matching, basic visibility checks, and the best single-camera pose, without IMU aid. Adding the components of \cref{sec:methodology} brings the median to 4.3\,mm, but the larger gain is in reliability. Position $P_{95}$ falls to 11.3\,mm and the outlier share from 21.4\% to 1.5\%, reductions by factors of 75 and 14, respectively. These results expose the central difficulty of anonymous constellations. The geometry permits a precise fit, but the tracker must repeatedly decide whether that fit belongs to the correct LEDs and controller.

Detection and pose validation must work together. False-blob rejection halves the outlier share to 10.7\%, but adding blob refinement raises it to 12.8\% and increases position $P_{95}$ from 238.2 to 310.3\,mm. More detections can also create spurious assignments, and the subsequent validation stage reduces the outlier share to 7.8\%. This incremental result does not measure the effect of removing refinement from the full system. We retain it to recover the observations needed for acquisition near bright backgrounds. In the example outside the dataset in \cref{fig:blob-detection}, a single pass keeps only two LEDs, below the four needed to acquire a pose, while the second pass retains six.

Motion provides further evidence when image geometry remains ambiguous. After constrained search, the vision-only motion check reduces position $P_{95}$ from 178.0 to 46.7\,mm. Multi-camera refinement brings it to 37.0\,mm, but leaves the outlier share at 4.6\%. IMU aid then reduces that share by two thirds, to 1.5\%, while the median position error stays at 4.3\,mm. A pose fitted to the other controller can explain several camera views, but it must also agree with the tracked controller's own motion. The improvement supports using the object's IMU throughout correspondence search and validation.

\begin{table}[tb]
    \centering
    \small
    \caption{\textbf{Tracking availability.} Vision-pose output compared against ground-truth trackability for each sequence and controller. A positive frame is trackable under our visibility protocol, and a predicted positive has a vision pose. These metrics measure agreement with trackability. Pose accuracy is evaluated separately in \cref{tab:accuracy}.}
    \label{tab:visibility}
    \setlength{\tabcolsep}{2.5pt}
\resizebox{\columnwidth}{!}{%
  \begin{tabular}{ll|cccc|cccc}
    \toprule
                     &                                                          & \multicolumn{4}{c|}{\textbf{Confusion Matrix [\%]}}
                     & \multicolumn{4}{c}{\textbf{Classification Metrics [\%]}}                                                                                                            \\
    \cmidrule(lr){3-6} \cmidrule(lr){7-10}
    \textbf{Dataset} & \textbf{Hand}
                     & \textbf{TP}                                              & \textbf{FP}                                         & \textbf{FN} & \textbf{TN}
                     & \textbf{Recall}                                          & \textbf{Precision}                                  & \textbf{F1}
                     & \textbf{Specificity}                                                                                                                                                \\
    \midrule
    Static Dark      & Left                                                     & 93.47 & 0.00 & 3.44 & 3.08 & 96.45 & 100.00 & 98.19 & 100.00 \\
                     & Right                                                    & 96.41 & 0.00 & 2.04 & 1.55 & 97.93 & 100.00 & 98.95 & 100.00 \\
    \midrule
    Walk Dark        & Left                                                     & 83.83 & 0.00 & 4.12 & 12.05 & 95.32 & 100.00 & 97.60 & 100.00 \\
                     & Right                                                    & 87.68 & 0.00 & 4.30 & 8.02 & 95.33 & 100.00 & 97.61 & 100.00 \\
    \midrule
    Static Easy      & Left                                                     & 85.11 & 0.00 & 5.44 & 9.45 & 94.00 & 100.00 & 96.91 & 100.00 \\
                     & Right                                                    & 86.84 & 0.00 & 5.27 & 7.89 & 94.28 & 100.00 & 97.06 & 100.00 \\
    \midrule
    Walk Easy        & Left                                                     & 82.96 & 0.00 & 5.59 & 11.44 & 93.68 & 100.00 & 96.74 & 100.00 \\
                     & Right                                                    & 84.45 & 0.00 & 4.48 & 11.07 & 94.97 & 100.00 & 97.42 & 100.00 \\
    \midrule
    Static Medium    & Left                                                     & 86.82 & 0.00 & 6.29 & 6.89 & 93.24 & 100.00 & 96.50 & 100.00 \\
                     & Right                                                    & 87.43 & 0.00 & 5.26 & 7.31 & 94.32 & 100.00 & 97.08 & 100.00 \\
    \midrule
    Walk Medium      & Left                                                     & 77.18 & 0.00 & 7.01 & 15.80 & 91.67 & 100.00 & 95.65 & 100.00 \\
                     & Right                                                    & 79.97 & 0.00 & 8.34 & 11.69 & 90.56 & 100.00 & 95.04 & 100.00 \\
    \midrule
    Static Hard      & Left                                                     & 76.53 & 0.00 & 8.91 & 14.56 & 89.57 & 100.00 & 94.50 & 100.00 \\
                     & Right                                                    & 81.54 & 0.00 & 12.23 & 6.24 & 86.96 & 100.00 & 93.03 & 100.00 \\
    \midrule
    Walk Hard        & Left                                                     & 66.03 & 0.00 & 14.09 & 19.87 & 82.41 & 100.00 & 90.36 & 100.00 \\
                     & Right                                                    & 62.07 & 0.00 & 15.39 & 22.54 & 80.13 & 100.00 & 88.97 & 100.00 \\
    \bottomrule
  \end{tabular}%
}
\\
\scriptsize
\vspace{0.5em}
\textit{%
\quad\textbf{Recall}~$TP/(TP+FN)$
\quad\textbf{Precision}~$TP/(TP+FP)$
\quad\textbf{F1}~$2\cdot\text{Precision}\cdot\text{Recall}/(\text{Precision}+\text{Recall})$
\quad\textbf{Specificity}~$TN/(TN+FP)$
\quad\textbf{TP/FP/FN/TN}~true/false positives/negatives, as a share of evaluated frames%
}
\end{table}

\paragraph{Tracking through changes in visibility.}
A missing vision pose can reflect the controller leaving the view or the tracker failing while enough LEDs remain visible. To distinguish these cases, the protocol of \cref{tab:visibility} applies the visibility checks of \cref{subsec:visibility} to the ground-truth poses, with a $90^\circ$ emission half-angle and an 8\,px image margin. A controller becomes trackable when one camera sees at least four LEDs and remains so with at least two LED observations across cameras. Gaps with fewer observations are excluded for up to 0.2\,s, after which tracking must be acquired again. Only vision poses count towards recall. In the table, TP and FN are trackable frames with and without a vision pose, while FP and TN are untrackable frames with and without one. These four counts are normalized over frames with valid ground truth after the protocol's exclusions.

Atosek reports no vision poses in frames labeled untrackable, giving 100\% precision and specificity under this protocol. Pose correctness is measured separately in \cref{tab:accuracy}. The harder sequences leave room for better recovery even within the available view. In Walk Hard, 20--23\% of evaluated frames are untrackable, while another 14--15\% are trackable but missed. Thus both visibility and recovery limit continuous tracking, even though the returned poses have median errors of only a few millimeters.

\begin{table}[t]
    \centering
    \footnotesize
    \caption{\textbf{Camera ablation.} The full system restricted to the camera subsets named in \cref{fig:devices}. Recall follows \cref{tab:visibility} with the same trackable frames, determined using all four cameras, for every subset. Errors and outlier shares are pooled over each configuration's reported poses from both controllers and all sequences of each motion type.}
    \label{tab:cam-ablation}
    \setlength{\tabcolsep}{4pt}
\resizebox{\columnwidth}{!}{%
  \begin{tabular}{ll|cccc}
    \toprule
     & \textbf{Metric} & $\mathbf{C_0}$ & $\mathbf{C_{0,1}}$ & $\mathbf{C_{0,2,3}}$ & $\mathbf{C_{0,1,2,3}}$ \\
    \midrule
    \multirow{4}{*}{\textbf{Walking}} & Recall [\%] & 51.6 & 65.1 & 88.9 & \textbf{91.6} \\
     & Outliers [\%] & 2.6 & 2.2 & 2.3 & \textbf{2.1} \\
     & Pos.\ error $P_{50}$ / $P_{95}$ [mm] & 4.2 / 13.6 & 4.2 / 12.8 & 4.4 / 13.6 & \textbf{4.4 / 13.3} \\
     & Rot.\ error $P_{50}$ / $P_{95}$ [$^\circ$] & 1.11 / 2.76 & 1.08 / 2.71 & 1.11 / 2.69 & \textbf{1.09 / 2.68} \\
    \midrule
    \multirow{4}{*}{\textbf{Static}} & Recall [\%] & 61.0 & 75.9 & 91.1 & \textbf{93.9} \\
     & Outliers [\%] & 1.7 & 1.2 & 1.2 & \textbf{1.0} \\
     & Pos.\ error $P_{50}$ / $P_{95}$ [mm] & 3.6 / 10.9 & 3.8 / 10.2 & 4.0 / 10.2 & \textbf{3.9 / 9.8} \\
     & Rot.\ error $P_{50}$ / $P_{95}$ [$^\circ$] & 1.00 / 2.56 & 0.96 / 2.49 & 0.96 / 2.47 & \textbf{0.95 / 2.41} \\
    \bottomrule
  \end{tabular}%
}
\\
\scriptsize
\vspace{0.5em}
\textit{%
  \textbf{Walking / Static}~Aggregate of both controllers and sequences per movement type\quad
  \textbf{Outliers}~poses with error above 20\,mm or 5$^\circ$\quad
  \textbf{Errors}~over all frames and controllers\quad%
  }
\end{table}

\paragraph{More cameras extend tracking coverage.}
One camera already gives a median position error of 4.2\,mm during walking, but recovers only 51.6\% of trackable frames (\cref{tab:cam-ablation}). Four cameras raise recall to 91.6\% while maintaining a similar median of 4.4\,mm. The main benefit is therefore making accurate poses available over more of the motion. Side views are particularly valuable. Replacing the second front camera with the two side cameras raises walking recall from 65.1 to 88.9\%, and this three-camera arrangement comes within 3 percentage points of all four cameras for both motion types. Across these different sets of reported poses, position $P_{95}$ varies by at most 1.1\,mm.

\begin{table}[t]
    \centering
    \footnotesize
    \caption{\textbf{Runtime.} Mean processing time per synchronized four-camera frame on an Intel Core i5-13600, including both controllers. FPS is computed from each recording's mean frame time. Runtime (Rt.) is the total processing time and Duration (Dur.) the recording length. The final row averages each column over recordings.}
    \label{tab:timing}
    \setlength{\tabcolsep}{3pt}
\resizebox{\columnwidth}{!}{%
  \begin{tabular}{l|cccc|ccc}
    \toprule
                     & \multicolumn{4}{c|}{\textbf{Time per frame [ms]}}                                                  & & & \\
    \cmidrule(lr){2-5}
    \textbf{Dataset} & \textbf{Blob det.} & \textbf{Pose est.} & \textbf{Other} & \textbf{Total} & \textbf{FPS}
                     & \textbf{Rt. [s]} & \textbf{Dur. [s]} \\
    \midrule
    Static Dark      & 2.71 & 5.11 & 0.55 & 8.37 & 119.5 & 62.2 & 123.7 \\
    Walk Dark        & 3.24 & 5.25 & 0.56 & 9.06 & 110.4 & 67.4 & 123.7 \\
    Static Easy      & 4.64 & 5.35 & 0.54 & 10.53 & 95.0 & 77.4 & 122.3 \\
    Walk Easy        & 4.65 & 5.58 & 0.55 & 10.78 & 92.7 & 77.9 & 120.3 \\
    Static Medium    & 5.38 & 9.12 & 0.56 & 15.07 & 66.4 & 110.5 & 122.0 \\
    Walk Medium      & 5.96 & 9.09 & 0.56 & 15.61 & 64.1 & 114.5 & 122.1 \\
    Static Hard      & 7.68 & 22.88 & 0.64 & 31.19 & 32.1 & 182.8 & 97.6 \\
    Walk Hard        & 7.52 & 18.27 & 0.55 & 26.34 & 38.0 & 149.6 & 94.5 \\
    \midrule
    \textbf{Mean} & \textbf{5.22} & \textbf{10.08} & \textbf{0.56} & \textbf{15.87} & \textbf{77.3} & \textbf{105.3} & \textbf{115.8} \\
    \bottomrule
  \end{tabular}%
}
\\
\scriptsize
\vspace{0.5em}
\textit{%
\quad\textbf{Other}~remaining tasks
\quad\textbf{Blob det.}~blob detection (\cref{fig:architecture}) \\
\quad\textbf{Pose est.}~pose estimation, including matching (\cref{fig:architecture})%
}
\end{table}

\paragraph{Processing cost follows difficulty.}
Atosek processes four camera images and both controllers in 15.87\,ms per frame on average across recordings (\cref{tab:timing}). Each sequence runs once without display on an Intel Core i5-13600, with blob detection across cameras in parallel worker processes. The pose-estimation stage includes correspondence search, validation, multi-camera refinement, and IMU fusion. Dark, Easy, and Medium sequences all average below the 16.7\,ms budget of the 60\,Hz controller images. Hard sequences require 26.34--31.19\,ms, with pose estimation accounting for most of the increase. Static Hard is slower than Walk Hard despite the stationary headset. Thus the full system keeps pace with the input on average in six of eight sequences, with the correspondence and pose-estimation stage remaining the main target for improving throughput on difficult motion.

\section{Conclusion}
\label{sec:conclusion}

We presented Atosek and, to our knowledge, the first public evaluation of an open head-worn multi-camera tracker for anonymous LED controller constellations. Atosek achieves median headset-relative errors of 4.3\,mm and 1.05$^\circ$. The incremental ablation shows the importance of rejecting incorrect correspondences, reducing position $P_{95}$ from 85\,cm to 1.1\,cm. Additional cameras extend tracking coverage, and the rigid-constellation formulation applies beyond XR. Tightly coupled inertial fusion and more general distractor rejection remain directions for improvement. Atosek and its dataset make this precise and inexpensive tracking setup open to reproducible evaluation and further development.

\FloatBarrier %
{
    \small

    \section*{LLM Usage Statement}

    OpenAI (Codex), Anthropic (Claude), and Google (Gemini) assisted by editing or refining text, analysis of experimental results, figure generation, and providing feedback. LLMs were also used to generate and refine implementation code, which was reviewed, tested, and refined by the authors. The authors take full responsibility for all submitted content.
    
    \bibliographystyle{ieeenat_fullname}
    \bibliography{strings,main}

\begin{thebibliography}{59}
\providecommand{\natexlab}[1]{#1}
\providecommand{\url}[1]{\texttt{#1}}
\expandafter\ifx\csname urlstyle\endcsname\relax
  \providecommand{\doi}[1]{doi: #1}\else
  \providecommand{\doi}{doi: \begingroup \urlstyle{rm}\Url}\fi

\bibitem[Balaji et~al.(2022)Balaji, Kimber, Li, Wu, Du, and
  Kim]{balajiRetroSphereSelfContainedPassive2022}
Ananta~Narayanan Balaji, Clayton Kimber, David Li, Shengzhi Wu, Ruofei Du, and
  David Kim.
\newblock {{RetroSphere}}: {{Self-Contained Passive 3D Controller Tracking}}
  for {{Augmented Reality}}.
\newblock \emph{Proceedings of the ACM on Interactive, Mobile, Wearable and
  Ubiquitous Technologies}, 6\penalty0 (4):\penalty0 1--36, 2022.

\bibitem[Banaszczyk et~al.(2024)Banaszczyk, {\L}ysakowski, Nowicki,
  Skrzypczy{\'n}ski, and Tadeja]{banaszczykHowAccuratePositioning2024}
Adam Banaszczyk, Miko{\l}aj {\L}ysakowski, Micha{\l}~R. Nowicki, Piotr
  Skrzypczy{\'n}ski, and S{\l}awomir~K. Tadeja.
\newblock How {{Accurate}} is the {{Positioning}} in {{VR}}? {{Using Motion
  Capture}} and {{Robotics}} to {{Compare Positioning Capabilities}} of
  {{Popular VR Headsets}}.
\newblock In \emph{2024 {{IEEE International Symposium}} on {{Mixed}} and
  {{Augmented Reality Adjunct}} ({{ISMAR-Adjunct}})}, pages 79--86, Bellevue,
  WA, USA, 2024. IEEE.

\bibitem[Banerjee et~al.(2025)Banerjee, Shkodrani, Moulon, Hampali, Han, Zhang,
  Zhang, Fountain, Miller, Basol, Newcombe, Wang, Engel, and
  Hodan]{banerjeeHOT3DHandObject2025a}
Prithviraj Banerjee, Sindi Shkodrani, Pierre Moulon, Shreyas Hampali, Shangchen
  Han, Fan Zhang, Linguang Zhang, Jade Fountain, Edward Miller, Selen Basol,
  Richard Newcombe, Robert Wang, Jakob~Julian Engel, and Tomas Hodan.
\newblock {{HOT3D}}: {{Hand}} and {{Object Tracking}} in {{3D}} from
  {{Egocentric Multi-View Videos}}.
\newblock In \emph{2025 {{IEEE}}/{{CVF Conference}} on {{Computer Vision}} and
  {{Pattern Recognition}} ({{CVPR}})}, pages 7061--7071, Nashville, TN, USA,
  2025. IEEE.

\bibitem[Bauersfeld and
  Scaramuzza(2025)]{bauersfeldMonocularEventCameraMotion2025}
Leonard Bauersfeld and Davide Scaramuzza.
\newblock A {{Monocular Event-Camera Motion Capture System}}, 2025.

\bibitem[Bonilla~Licea et~al.(2025)Bonilla~Licea, Walter, Ghogho, and
  Saska]{bonillaliceaOpticalCommunicationbasedIdentification2025}
Daniel Bonilla~Licea, Viktor Walter, Mounir Ghogho, and Martin Saska.
\newblock Optical communication-based identification for multi-{{UAV}} systems:
  Theory and practice.
\newblock \emph{Autonomous Robots}, 49\penalty0 (3):\penalty0 24, 2025.

\bibitem[Borges et~al.(2018)Borges, Symington, Coltin, Smith, and
  Ventura]{borgesHTCViveAnalysis2018b}
Miguel Borges, Andrew Symington, Brian Coltin, Trey Smith, and Rodrigo Ventura.
\newblock {{HTC Vive}}: {{Analysis}} and {{Accuracy Improvement}}.
\newblock In \emph{2018 {{IEEE}}/{{RSJ International Conference}} on
  {{Intelligent Robots}} and {{Systems}} ({{IROS}})}, pages 2610--2615, Madrid,
  2018. IEEE.

\bibitem[Breitenmoser et~al.(2011)Breitenmoser, Kneip, and
  Siegwart]{breitenmoserMonocularVisionbasedSystem2011}
A. Breitenmoser, L. Kneip, and R. Siegwart.
\newblock A monocular vision-based system for {{6D}} relative robot
  localization.
\newblock In \emph{2011 {{IEEE}}/{{RSJ International Conference}} on
  {{Intelligent Robots}} and {{Systems}}}, pages 79--85, San Francisco, CA,
  2011. IEEE.

\bibitem[Bubn{\'i}k and Havran(2015)]{bubnikLightChisel6DOF2015}
V. Bubn{\'i}k and V. Havran.
\newblock Light {{Chisel}}: {{6DOF Pen Tracking}}.
\newblock \emph{Computer Graphics Forum}, 34\penalty0 (2):\penalty0 325--336,
  2015.

\bibitem[Burri et~al.(2016)Burri, Nikolic, Gohl, Schneider, Rehder, Omari,
  Achtelik, and Siegwart]{burriEuRoCMicroAerial2016a}
Michael Burri, Janosch Nikolic, Pascal Gohl, Thomas Schneider, Joern Rehder,
  Sammy Omari, Markus~W Achtelik, and Roland Siegwart.
\newblock The {{EuRoC}} micro aerial vehicle datasets.
\newblock \emph{The International Journal of Robotics Research}, 35\penalty0
  (10):\penalty0 1157--1163, 2016.

\bibitem[Campbell et~al.(2017)Campbell, Petersson, Kneip, and
  Li]{campbellGloballyOptimalInlierSet2017}
Dylan Campbell, Lars Petersson, Laurent Kneip, and Hongdong Li.
\newblock Globally-{{Optimal Inlier Set Maximisation}} for {{Simultaneous
  Camera Pose}} and {{Feature Correspondence}}.
\newblock In \emph{2017 {{IEEE International Conference}} on {{Computer
  Vision}} ({{ICCV}})}, pages 1--10, Venice, 2017. IEEE.

\bibitem[Campbell et~al.(2019)Campbell, Petersson, Kneip, Li, and
  Gould]{campbellAlignmentSpheresGloballyOptimal2019}
Dylan Campbell, Lars Petersson, Laurent Kneip, Hongdong Li, and Stephen Gould.
\newblock The {{Alignment}} of the {{Spheres}}: {{Globally-Optimal Spherical
  Mixture Alignment}} for {{Camera Pose Estimation}}.
\newblock In \emph{2019 {{IEEE}}/{{CVF Conference}} on {{Computer Vision}} and
  {{Pattern Recognition}} ({{CVPR}})}, pages 11788--11798, Long Beach, CA, USA,
  2019. IEEE.

\bibitem[Campbell et~al.(2020)Campbell, Liu, and
  Gould]{campbellSolvingBlindPerspectivenPoint2020}
Dylan Campbell, Liu Liu, and Stephen Gould.
\newblock Solving the {{Blind Perspective}}-n-{{Point Problem End}}-to-{{End}}
  with {{Robust Differentiable Geometric Optimization}}.
\newblock In \emph{Computer {{Vision}} -- {{ECCV}} 2020}, pages 244--261.
  Springer International Publishing, Cham, 2020.

\bibitem[Censi et~al.(2013)Censi, Strubel, Brandli, Delbruck, and
  Scaramuzza]{censiLowlatencyLocalizationActive2013a}
Andrea Censi, Jonas Strubel, Christian Brandli, Tobi Delbruck, and Davide
  Scaramuzza.
\newblock Low-latency localization by active {{LED}} markers tracking using a
  dynamic vision sensor.
\newblock In \emph{2013 {{IEEE}}/{{RSJ International Conference}} on
  {{Intelligent Robots}} and {{Systems}}}, pages 891--898, 2013.

\bibitem[David et~al.(2004)David, DeMenthon, Duraiswami, and
  Samet]{davidSoftPOSITSimultaneousPose2004a}
Philip David, Daniel DeMenthon, Ramani Duraiswami, and Hanan Samet.
\newblock {{SoftPOSIT}}: {{Simultaneous Pose}} and {{Correspondence
  Determination}}.
\newblock \emph{International Journal of Computer Vision}, 59\penalty0
  (3):\penalty0 259--284, 2004.

\bibitem[{de Mayo} et~al.(2025){de Mayo}, Cremers, and
  Pire]{demayoMonadoSLAMDataset2025}
Mateo {de Mayo}, Daniel Cremers, and Taih{\'u} Pire.
\newblock The {{Monado SLAM Dataset}} for {{Egocentric Visual-Inertial
  Tracking}}.
\newblock In \emph{2025 {{IEEE}}/{{RSJ International Conference}} on
  {{Intelligent Robots}} and {{Systems}} ({{IROS}})}, pages 13111--13118, 2025.

\bibitem[Delmerico et~al.(2022)Delmerico, Poranne, Bogo, Oleynikova,
  Vollenweider, Coros, Nieto, and
  Pollefeys]{delmericoSpatialComputingIntuitive2022}
Jeffrey Delmerico, Roi Poranne, Federica Bogo, Helen Oleynikova, Eric
  Vollenweider, Stelian Coros, Juan Nieto, and Marc Pollefeys.
\newblock Spatial {{Computing}} and {{Intuitive Interaction}}: {{Bringing Mixed
  Reality}} and {{Robotics Together}}.
\newblock \emph{IEEE Robotics \& Automation Magazine}, 29\penalty0
  (1):\penalty0 45--57, 2022.

\bibitem[Dementhon and Davis(1995)]{dementhonModelbasedObjectPose1995}
Daniel~F. Dementhon and Larry~S. Davis.
\newblock Model-based object pose in 25 lines of code.
\newblock \emph{International Journal of Computer Vision}, 15\penalty0
  (1-2):\penalty0 123--141, 1995.

\bibitem[Ebmer et~al.(2024)Ebmer, Loch, Vu, Mecca, Haessig, {Hartl-Nesic},
  Vincze, and Kugi]{ebmerRealtime6DoFPose2024}
Gerald Ebmer, Adam Loch, Minh~Nhat Vu, Roberto Mecca, Germain Haessig,
  Christian {Hartl-Nesic}, Markus Vincze, and Andreas Kugi.
\newblock Real-time 6-{{DoF Pose Estimation}} by an {{Event}}-based {{Camera}}
  using {{Active LED Markers}}.
\newblock In \emph{2024 {{IEEE}}/{{CVF Winter Conference}} on {{Applications}}
  of {{Computer Vision}} ({{WACV}})}, pages 8122--8131, 2024.

\bibitem[Faessler et~al.(2014)Faessler, Mueggler, Schwabe, and
  Scaramuzza]{faesslerMonocularPoseEstimation2014}
Matthias Faessler, Elias Mueggler, Karl Schwabe, and Davide Scaramuzza.
\newblock A monocular pose estimation system based on infrared {{LEDs}}.
\newblock In \emph{2014 {{IEEE International Conference}} on {{Robotics}} and
  {{Automation}} ({{ICRA}})}, pages 907--913, 2014.

\bibitem[Fischler and Bolles(1987)]{fischlerRandomSampleConsensus1987}
Martin~A. Fischler and Robert~C. Bolles.
\newblock Random {{Sample Consensus}}: {{A Paradigm}} for {{Model Fitting}}
  with {{Applications}} to {{Image Analysis}} and {{Automated Cartography}}.
\newblock In \emph{Readings in {{Computer Vision}}}, pages 726--740. Elsevier,
  1987.

\bibitem[Ghorbani and Black(2021)]{ghorbaniSOMASolvingOptical2021}
Nima Ghorbani and Michael~J. Black.
\newblock {{SOMA}}: {{Solving Optical Marker-Based MoCap Automatically}}.
\newblock In \emph{2021 {{IEEE}}/{{CVF International Conference}} on {{Computer
  Vision}} ({{ICCV}})}, pages 11097--11106, Montreal, QC, Canada, 2021. IEEE.

\bibitem[Gsaxner et~al.(2021)Gsaxner, Li, Pepe, Schmalstieg, and
  Egger]{gsaxnerInsideOutInstrumentTracking2021}
Christina Gsaxner, Jianning Li, Antonio Pepe, Dieter Schmalstieg, and Jan
  Egger.
\newblock Inside-{{Out Instrument Tracking}} for {{Surgical Navigation}} in
  {{Augmented Reality}}.
\newblock In \emph{Proceedings of the 27th {{ACM Symposium}} on {{Virtual
  Reality Software}} and {{Technology}}}, pages 1--11, New York, NY, USA, 2021.
  Association for Computing Machinery.

\bibitem[Han et~al.(2018)Han, Liu, Wang, Ye, Twigg, and
  Kin]{hanOnlineOpticalMarkerbased2018}
Shangchen Han, Beibei Liu, Robert Wang, Yuting Ye, Christopher~D. Twigg, and
  Kenrick Kin.
\newblock Online optical marker-based hand tracking with deep labels.
\newblock \emph{ACM Transactions on Graphics}, 37\penalty0 (4):\penalty0 1--10,
  2018.

\bibitem[Holzwarth et~al.(2021)Holzwarth, Gisler, Hirt, and
  Kunz]{holzwarthComparingAccuracyPrecision2021b}
Valentin Holzwarth, Joy Gisler, Christian Hirt, and Andreas Kunz.
\newblock Comparing the {{Accuracy}} and {{Precision}} of {{SteamVR Tracking}}
  2.0 and {{Oculus Quest}} 2 in a {{Room Scale Setup}}.
\newblock In \emph{Proceedings of the 2021 5th {{International Conference}} on
  {{Virtual}} and {{Augmented Reality Simulations}}}, pages 42--46, New York,
  NY, USA, 2021. Association for Computing Machinery.

\bibitem[Iqbal and {Rodriguez y
  Baena}(2022)]{iqbalSemiAutomaticInfraredCalibration2022}
Hisham Iqbal and Ferdinando {Rodriguez y Baena}.
\newblock Semi-{{Automatic Infrared Calibration}} for {{Augmented Reality
  Systems}} in {{Surgery}}.
\newblock In \emph{2022 {{IEEE}}/{{RSJ International Conference}} on
  {{Intelligent Robots}} and {{Systems}} ({{IROS}})}, pages 4957--4964, 2022.

\bibitem[Kannala and Brandt(2006)]{kannalaGenericCameraModel2006a}
J. Kannala and S.S. Brandt.
\newblock A generic camera model and calibration method for conventional,
  wide-angle, and fish-eye lenses.
\newblock \emph{IEEE Transactions on Pattern Analysis and Machine
  Intelligence}, 28\penalty0 (8):\penalty0 1335--1340, 2006.

\bibitem[Kuhn(1955)]{kuhnHungarianMethodAssignment1955}
H.~W. Kuhn.
\newblock The {{Hungarian}} method for the assignment problem.
\newblock \emph{Naval Research Logistics Quarterly}, 2\penalty0 (1-2):\penalty0
  83--97, 1955.

\bibitem[Kukelova et~al.(2011)Kukelova, Bujnak, and
  Pajdla]{kukelovaClosedFormSolutionsMinimal2011}
Zuzana Kukelova, Martin Bujnak, and Tomas Pajdla.
\newblock Closed-{{Form Solutions}} to {{Minimal Absolute Pose Problems}} with
  {{Known Vertical Direction}}.
\newblock In \emph{Computer {{Vision}} -- {{ACCV}} 2010}, pages 216--229.
  Springer Berlin Heidelberg, Berlin, Heidelberg, 2011.

\bibitem[Kunz et~al.(2020)Kunz, Maurer, Kees, Henrich, Marzi, Hlav{\'a}{\v c},
  Schneider, and {Mathis-Ullrich}]{kunzInfraredMarkerTracking2020}
Christian Kunz, Paulina Maurer, Fabian Kees, Pit Henrich, Christian Marzi,
  Michal Hlav{\'a}{\v c}, Max Schneider, and Franziska {Mathis-Ullrich}.
\newblock Infrared marker tracking with the {{HoloLens}} for neurosurgical
  interventions.
\newblock \emph{Current Directions in Biomedical Engineering}, 6\penalty0 (1),
  2020.

\bibitem[LaValle et~al.(2024)LaValle, Center, Ojala, Pouke, Prencipe, Sakcak,
  Suomalainen, Timperi, and Weinstein]{lavalleVirtualRealityEmerging2024a}
Steven~M. LaValle, Evan~G. Center, Timo Ojala, Matti Pouke, Nicoletta Prencipe,
  Basak Sakcak, Markku Suomalainen, Kalle~G. Timperi, and Vadim Weinstein.
\newblock From {{Virtual Reality}} to the {{Emerging Discipline}} of
  {{Perception Engineering}}.
\newblock \emph{Annual Review of Control, Robotics, and Autonomous Systems},
  7:\penalty0 409--436, 2024.

\bibitem[Lepetit et~al.(2009)Lepetit, {Moreno-Noguer}, and
  Fua]{lepetitEPnPAccurateSolution2009}
Vincent Lepetit, Francesc {Moreno-Noguer}, and Pascal Fua.
\newblock {{EPnP}}: {{An Accurate O}}(n) {{Solution}} to the {{PnP Problem}}.
\newblock \emph{International Journal of Computer Vision}, 81\penalty0
  (2):\penalty0 155--166, 2009.

\bibitem[Liu et~al.(2020)Liu, Campbell, Li, Zhou, Song, and
  Yang]{liuLearning2D3DCorrespondences2020}
Liu Liu, Dylan Campbell, Hongdong Li, Dingfu Zhou, Xibin Song, and Ruigang
  Yang.
\newblock Learning {{2D-3D}} correspondences to solve the blind
  perspective-n-point problem.
\newblock \emph{arXiv preprint arXiv:2003.06752}, 2020.

\bibitem[{Martin-Gomez} et~al.(2024){Martin-Gomez}, Li, Song, Yang, Wang, Ding,
  Navab, Zhao, and Armand]{martin-gomezSTTARSurgicalTool2024}
Alejandro {Martin-Gomez}, Haowei Li, Tianyu Song, Sheng Yang, Guangzhi Wang,
  Hui Ding, Nassir Navab, Zhe Zhao, and Mehran Armand.
\newblock {{STTAR}}: {{Surgical Tool Tracking Using Off}}-the-{{Shelf Augmented
  Reality Head-Mounted Displays}}.
\newblock \emph{IEEE Transactions on Visualization and Computer Graphics},
  30\penalty0 (7):\penalty0 3578--3593, 2024.

\bibitem[Melim(2019)]{melimIncreasingFidelityConstellationtracked2019}
Andrew Melim.
\newblock Increasing fidelity with constellation-tracked controllers, 2019.

\bibitem[Monica and Aleotti(2022)]{monicaEvaluationOculusRift2022a}
Riccardo Monica and Jacopo Aleotti.
\newblock Evaluation of the {{Oculus Rift S}} tracking system in room scale
  virtual reality.
\newblock \emph{Virtual Reality}, 26\penalty0 (4):\penalty0 1335--1345, 2022.

\bibitem[{Moreno-Noguer} et~al.(2008){Moreno-Noguer}, Lepetit, and
  Fua]{moreno-noguerPosePriorsSimultaneously2008}
Francesc {Moreno-Noguer}, Vincent Lepetit, and Pascal Fua.
\newblock Pose {{Priors}} for {{Simultaneously Solving Alignment}} and
  {{Correspondence}}.
\newblock In \emph{Computer {{Vision}} -- {{ECCV}} 2008}, pages 405--418.
  Springer Berlin Heidelberg, Berlin, Heidelberg, 2008.

\bibitem[Naimark and Foxlin(2005)]{naimarkEncodedLEDSystem2005}
L. Naimark and E. Foxlin.
\newblock Encoded {{LED}} system for optical trackers.
\newblock In \emph{Fourth {{IEEE}} and {{ACM International Symposium}} on
  {{Mixed}} and {{Augmented Reality}} ({{ISMAR}}'05)}, pages 150--153, Vienna,
  Austria, 2005. IEEE.

\bibitem[Olson(2011)]{olsonAprilTagRobustFlexible2011a}
Edwin Olson.
\newblock {{AprilTag}}: {{A}} robust and flexible visual fiducial system.
\newblock In \emph{2011 {{IEEE International Conference}} on {{Robotics}} and
  {{Automation}}}, pages 3400--3407, Shanghai, China, 2011. IEEE.

\bibitem[Ozturk et~al.(2026)Ozturk, Akan, Wang, and
  Batten]{ozturkTinyCVIOConstellationAidedVisualInertial2026}
Derin Ozturk, Kaan Akan, Irwin Wang, and Christopher Batten.
\newblock {{TinyCVIO}}: {{A Constellation-Aided Visual-Inertial Odometry
  System}} for {{Nanodrones}}, 2026.

\bibitem[Pan et~al.(2024)Pan, Zheng, Jiang, Zeng, Kou, Wang, and
  Jin]{panRoMoRobustSolver2024}
Xiaoyu Pan, Bowen Zheng, Xinwei Jiang, Zijiao Zeng, Qilong Kou, He Wang, and
  Xiaogang Jin.
\newblock {{RoMo}}: {{A Robust Solver}} for {{Full}}-body {{Unlabeled Optical
  Motion Capture}}.
\newblock In \emph{{{SIGGRAPH Asia}} 2024 {{Conference Papers}}}, pages 1--11,
  Tokyo Japan, 2024. ACM.

\bibitem[Pandey et~al.(2018)Pandey, Pidlypenskyi, Yang, and
  {Kaeser-Chen}]{pandeyEfficient6DoFTracking2018a}
Rohit Pandey, Pavel Pidlypenskyi, Shuoran Yang, and Christine {Kaeser-Chen}.
\newblock Efficient 6-{{DoF Tracking}} of {{Handheld Objects}} from an
  {{Egocentric Viewpoint}}.
\newblock In \emph{Computer {{Vision}} -- {{ECCV}} 2018}, pages 426--441, Cham,
  2018. Springer International Publishing.

\bibitem[Pintaric and Kaufmann(2007)]{pintaric2007affordable}
Thomas Pintaric and Hannes Kaufmann.
\newblock Affordable infrared-optical pose tracking for virtual and augmented
  reality.
\newblock In \emph{{{IEEE VR}} Workshop on Trends and Issues in Tracking for
  Virtual Environments}, pages 44--51, Aachen, 2007. Shaker Verlag.

\bibitem[Puljiz et~al.(2022)Puljiz, Vasilache, Mende, and
  Hein]{puljiz2022insideout}
David Puljiz, Alexandru~George Vasilache, Michael Mende, and Bj{\"o}rn Hein.
\newblock Inside-out infrared marker tracking via head mounted displays for
  smart robot programming.
\newblock In \emph{5th International Workshop on Virtual, Augmented, and Mixed
  Reality for {{HRI}}}, 2022.

\bibitem[Qin et~al.(2018)Qin, Li, and Shen]{qinVINSMonoRobustVersatile2018a}
Tong Qin, Peiliang Li, and Shaojie Shen.
\newblock {{VINS-Mono}}: {{A Robust}} and {{Versatile Monocular Visual-Inertial
  State Estimator}}.
\newblock \emph{IEEE Transactions on Robotics}, 34\penalty0 (4):\penalty0
  1004--1020, 2018.

\bibitem[Santucci et~al.(2026)Santucci, {de Mayo}, Cremers, and
  Pire]{santucciRootSLAMSquareRoot2026b}
Tom{\'a}s Santucci, Mateo {de Mayo}, Daniel Cremers, and Taih{\'u} Pire.
\newblock {{RootSLAM}}: {{Square Root Bundle Adjustment}} for {{Visual-Inertial
  SLAM}}, 2026.

\bibitem[Shu et~al.(2026)Shu, Bei, Dai, Li, Chen, and
  Wang]{shuMoCap2GTHighPrecisionGround2026}
Zichao Shu, Shitao Bei, Jicheng Dai, Lijun Li, Zetao Chen, and Jianyu Wang.
\newblock {{MoCap2GT}}: {{A High-Precision Ground Truth Estimator}} for {{SLAM
  Benchmarking Based}} on {{Motion Capture}} and {{IMU Fusion}}.
\newblock \emph{IEEE Robotics and Automation Letters}, 11\penalty0
  (2):\penalty0 1538--1545, 2026.

\bibitem[Streli et~al.(2023)Streli, Armani, Cheng, and
  Holz]{streliHOOVHandOutOfView2023}
Paul Streli, Rayan Armani, Yi~Fei Cheng, and Christian Holz.
\newblock {{HOOV}}: {{Hand Out-Of-View Tracking}} for {{Proprioceptive
  Interaction}} using {{Inertial Sensing}}.
\newblock In \emph{Proceedings of the 2023 {{CHI Conference}} on {{Human
  Factors}} in {{Computing Systems}}}, pages 1--16, Hamburg Germany, 2023. ACM.

\bibitem[Terzakis and Lourakis(2020)]{terzakisConsistentlyFastGlobally2020}
George Terzakis and Manolis Lourakis.
\newblock A {{Consistently Fast}} and {{Globally Optimal Solution}} to the
  {{Perspective}}-n-{{Point Problem}}.
\newblock In \emph{Computer {{Vision}} -- {{ECCV}} 2020}, pages 478--494.
  Springer International Publishing, Cham, 2020.

\bibitem[Tofighi et~al.(2026)Tofighi, Robic, Morbidi, and
  Vasseur]{tofighiEventBasedOpticalMarker2026}
Nafiseh~Jabbari Tofighi, Maxime Robic, Fabio Morbidi, and Pascal Vasseur.
\newblock Event-{{Based Optical Marker Systems}}: {{A Survey}}.
\newblock \emph{IEEE Robotics \& Automation Magazine}, pages 2--13, 2026.

\bibitem[Topley and Richards(2020)]{topleyComparisonCurrentlyAvailable2020}
Matt Topley and James~G. Richards.
\newblock A comparison of currently available optoelectronic motion capture
  systems.
\newblock \emph{Journal of Biomechanics}, 106:\penalty0 109820, 2020.

\bibitem[Usenko et~al.(2020)Usenko, Demmel, Schubert, St{\"u}ckler, and
  Cremers]{usenkoBasaltVisualInertialMapping2020}
Vladyslav Usenko, Nikolaus Demmel, David Schubert, J{\"o}rg St{\"u}ckler, and
  Daniel Cremers.
\newblock Visual-{{Inertial Mapping}} with {{Non-Linear Factor Recovery}}.
\newblock \emph{IEEE Robotics and Automation Letters}, 5\penalty0 (2):\penalty0
  422--429, 2020.

\bibitem[Welch and Bishop(1997)]{welchSCAATIncrementalTracking1997}
Greg Welch and Gary Bishop.
\newblock {{SCAAT}}: Incremental tracking with incomplete information.
\newblock In \emph{Proceedings of the 24th Annual Conference on {{Computer}}
  Graphics and Interactive Techniques - {{SIGGRAPH}} '97}, pages 333--344, Not
  Known, 1997. ACM Press.

\bibitem[Welch and Foxlin(2002)]{welchMotionTrackingNo2002}
G. Welch and E. Foxlin.
\newblock Motion tracking: No silver bullet, but a respectable arsenal.
\newblock \emph{IEEE Computer Graphics and Applications}, 22\penalty0
  (6):\penalty0 24--38, 2002.

\bibitem[Welch et~al.(2001)Welch, Bishop, Vicci, Brumback, Keller, and
  Colucci]{welchHighPerformanceWideAreaOptical2001}
Greg Welch, Gary Bishop, Leandra Vicci, Stephen Brumback, Kurtis Keller, and
  D'nardo Colucci.
\newblock High-{{Performance Wide-Area Optical Tracking}}: {{The HiBall
  Tracking System}}.
\newblock \emph{Presence: Teleoperators and Virtual Environments}, 10\penalty0
  (1):\penalty0 1--21, 2001.

\bibitem[Wu et~al.(2017)Wu, Wang, Kin, Twigg, Han, Yang, and
  Chien]{wuDodecaPenAccurate6DoF2017}
Po-Chen Wu, Robert Wang, Kenrick Kin, Christopher Twigg, Shangchen Han,
  Ming-Hsuan Yang, and Shao-Yi Chien.
\newblock {{DodecaPen}}: {{Accurate 6DoF Tracking}} of a {{Passive Stylus}}.
\newblock In \emph{Proceedings of the 30th {{Annual ACM Symposium}} on {{User
  Interface Software}} and {{Technology}}}, pages 365--374, New York, NY, USA,
  2017. Association for Computing Machinery.

\bibitem[Xia and Pei(2023)]{xiaExtendedPreintegrationRelative2023}
Ruican Xia and Hailong Pei.
\newblock Extended {{Preintegration}} for {{Relative State Estimation}} of
  {{Leader-Follower Platform}}, 2023.

\bibitem[{Xiao-Shan Gao} et~al.(2003){Xiao-Shan Gao}, {Xiao-Rong Hou},
  {Jianliang Tang}, and {Hang-Fei
  Cheng}]{xiao-shangaoCompleteSolutionClassification2003}
{Xiao-Shan Gao}, {Xiao-Rong Hou}, {Jianliang Tang}, and {Hang-Fei Cheng}.
\newblock Complete solution classification for the perspective-three-point
  problem.
\newblock \emph{IEEE Transactions on Pattern Analysis and Machine
  Intelligence}, 25\penalty0 (8):\penalty0 930--943, 2003.

\bibitem[Yuan et~al.(2026)Yuan, Kappler, Zhang, Chen, Morbidi, Vasseur,
  Demonceaux, and Fraundorfer]{yuanHeightconstrained2pointMinimal2026}
Runze Yuan, Alexander Kappler, Jun Zhang, Kuangyi Chen, Fabio Morbidi, Pascal
  Vasseur, C{\'e}dric Demonceaux, and Friedrich Fraundorfer.
\newblock A height-constrained 2-point minimal solver for pose estimation from
  active {{LED}} markers with event cameras.
\newblock In \emph{{{IEEE}}/{{RSJ}} International Conference on Intelligent
  Robots and Systems ({{IROS}})}, 2026.

\bibitem[Zhao et~al.(2025)Zhao, Tang, Wang, Li, Dave, Tao, Twigg, and
  Wang]{zhaoEgoBody3MEgocentricBody2025}
Amy Zhao, Chengcheng Tang, Lezi Wang, Yijing Li, Mihika Dave, Lingling Tao,
  Christopher~D. Twigg, and Robert~Y. Wang.
\newblock {{EgoBody3M}}: {{Egocentric Body Tracking}} on a {{VR Headset}} using
  a {{Diverse Dataset}}.
\newblock In \emph{Computer {{Vision}} -- {{ECCV}} 2024}, pages 375--392.
  Springer Nature Switzerland, Cham, 2025.

\end{thebibliography}
}

\ifsupplementary
\clearpage
\ifmainpaper\else\keeppages\fi
\maketitlesupplementary
\appendix

This supplementary material provides additional details on the dataset calibration and alignment, followed by extended evaluation of per-sequence and per-controller errors, ablations, and a SLAM-based evaluation for completeness. It concludes with an expanded description of our method formulation, implementation details, and thresholds used in our experiments.

\section{Dataset Details}
\label{supp:dataset}

All persons appearing in the datasets or in any part of this work consented to appear in the work and their faces have been anonymized through blur or low resolution. \Cref{fig:setup} shows the recording setup of \cref{sec:dataset}. Controller ground truth poses are reported and evaluated relative to the headset, were obtained from motion capture (mocap), and then refined with the following alignments.

\noindent\textbf{Mocap Rigid Bodies and IMUs.} The transform between each mocap rigid body origin and the corresponding IMU comes from the spatial and temporal alignment of \cref{sec:dataset}. A time offset aligns the gyroscope measurements with the angular velocity of the mocap track.

\noindent\textbf{LED frame.} For each controller, the transform from the LED frame to its mocap rigid body (through its IMU) is fitted on synchronized high-confidence vision and mocap poses (many inliers, small reprojection error) pooled over all eight sequences, as an error-weighted mean of the per-frame transforms with iterative outlier removal.

\noindent\textbf{Clock alignment.} The headset IMU and camera timestamps are hardware synchronized, and the mocap tracks are shifted onto them through three links. First, each device's IMU clock is aligned to the mocap clock by the alignment above. Second, we find that the controller IMU timestamps lag the camera timestamps by about 7.6\,ms (standard deviation 0.24\,ms over the 16 sequence-controller pairs). This offset is found by cross-correlating the angular velocity of the vision poses with the gyroscope and with motion capture.

\noindent\textbf{Clock drift.} The third link accounts for linear drift between mocap and headset clocks. Per-sequence estimates showed a wide ($\sim$2\,ms) drift range in the sequences. To avoid overfitting to each sequence and assuming clock behavior did not change significantly during the recording session, we fit a single drift rate across all sequences. For this, we estimate a linear drift rate from each controller between high-confidence vision poses and mocap. With a 0.5\,ms/min search step we find 2.5\,ms/min to be the best fit for both controllers (\cref{fig:clockdrift}a). As a sanity check and, again, to avoid overfitting to a single sequence we refit a drift rate per controller using all but one sequence. \cref{fig:clockdrift}b shows that all estimates from this check lie very close to our target 2.5\,ms/min fit, at most within 0.19\,ms/min.

\begin{figure}[h]
    \centering
    \includegraphics[width=\columnwidth]{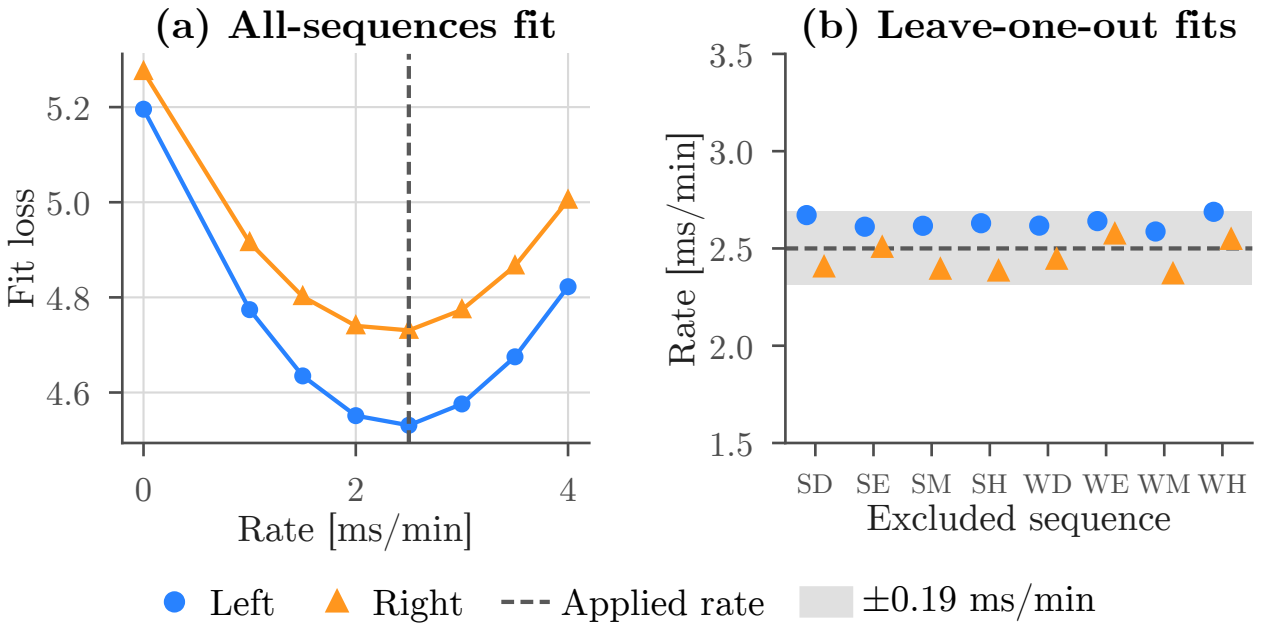}
    \caption{\textbf{Clock drift.} (a) Clock drift rate fitted on all inlier poses per controller. No drift correction shows the highest error implying such fit is needed. (b) Drift rate refitted freely with the sequence on the horizontal axis left out (S/W: static/walking; D/E/M/H: dark/easy/medium/hard). The shaded band spans the largest deviation of a refit from the applied rate ($\pm$0.19\,ms/min).}

    \label{fig:clockdrift}
\end{figure}

Mocap does not observe the LED frame directly, so spatial and controller clock alignment rely on vision and may absorb a shared fixed bias. However, high-confidence observations across varied poses determine just one transform and clock model per controller, fixed across all sequences. These cannot selectively align individual poses or segments, preserving evaluation of tracking errors across motion and visibility conditions.

\begin{figure}[t]
    \centering
    \includegraphics[width=\columnwidth]{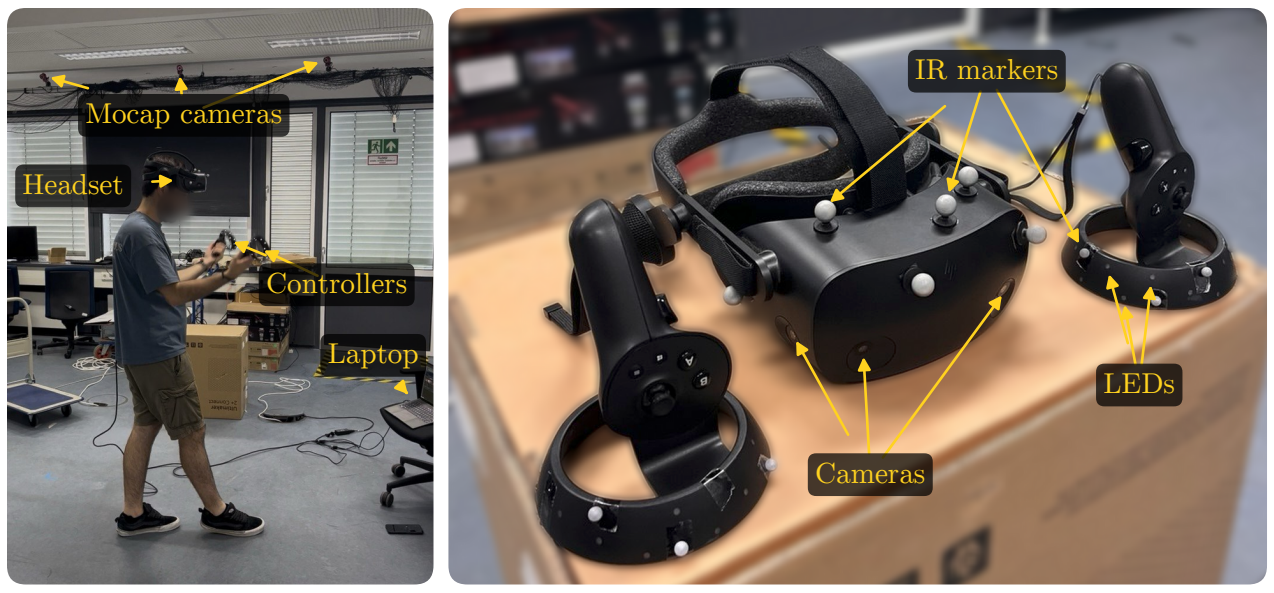}
    \caption{\textbf{Recording setup.} The headset and both controllers are instrumented with retroreflective mocap markers (OptiTrack) to obtain ground-truth poses. LEDs are not infrared and thus do not interfere with the ground-truth capture.}
    \label{fig:setup}
\end{figure}

\section{Additional Evaluation Details}
\label{supp:evaluation}

\subsection{Error versus Velocity and Time}
\label{supp:error-velocity-time}

To visualize the behavior of how tracking error is affected by controller speed, we group position and rotation error by velocity in \Cref{fig:velocity}. As expected, not only error, but also standard deviation (and thus uncertainty) of the tracked pose tends to increase in all sequences as the controller moves faster. However, Atosek does not degrade catastrophically and the effect is relatively well constrained. \cref{fig:error-time} on the other hand shows a detailed second-by-second, and per-sequence error behavior of both position and orientation. Error can spike significantly on certain challenging moments of the sequences.

\subsection{Ablation Metrics}
\label{supp:ablation-metrics}

\Cref{tab:ablation} expands the incremental ablation of \cref{tab:ablation-compact} by sequence and controller. The neighborhood graphs, search tiers, and basic reprojection gates are shared across all columns. Each column adds a group of components, so its gain is conditional on the preceding groups. Exhaustive search is restricted to the neighborhood graphs of \cref{subsec:bruteforce} to keep its runtime practical.

\begin{table*}[t]
    \centering
    \footnotesize
    \caption{\textbf{Detailed incremental ablation}. Each cell shows $P_{50}/P_{95}$ errors over all tracked frames. The table expands \cref{tab:ablation-compact} with details per sequence and controller and components follow \cref{sec:methodology}.}
    \label{tab:ablation}
    \setlength{\tabcolsep}{1.5pt}
\resizebox{\textwidth}{!}{%
  \begin{tabular}{ll|cccccccc|cccccccc}
    \toprule
    \multirow{2}{*}[-2.5pt]{\textbf{Dataset}} & \multirow{2}{*}[-2.5pt]{} & \multicolumn{8}{c|}{\textbf{Position Error [mm]}} & \multicolumn{8}{c}{\textbf{Orientation Error [$^\circ$]}} \\
    \cmidrule(lr){3-10} \cmidrule(lr){11-18}
     &  & \textbf{Baseline} & \shortstack{\textbf{+ False-blob}\\\textbf{Rejection}} & \shortstack{\textbf{+ Blob}\\\textbf{Refinement$^*$}} & \shortstack{\textbf{+ Pose}\\\textbf{Validation}} & \shortstack{\textbf{+ Constrained}\\\textbf{Search}} & \shortstack{\textbf{+ Outlier}\\\textbf{Rejection}} & \shortstack{\textbf{+ Multi-}\\\textbf{Camera}} & \shortstack{\textbf{+ IMU}\\\textbf{Aid}} & \textbf{Baseline} & \shortstack{\textbf{+ False-blob}\\\textbf{Rejection}} & \shortstack{\textbf{+ Blob}\\\textbf{Refinement$^*$}} & \shortstack{\textbf{+ Pose}\\\textbf{Validation}} & \shortstack{\textbf{+ Constrained}\\\textbf{Search}} & \shortstack{\textbf{+ Outlier}\\\textbf{Rejection}} & \shortstack{\textbf{+ Multi-}\\\textbf{Camera}} & \shortstack{\textbf{+ IMU}\\\textbf{Aid}} \\
    \midrule
    \multirow{2}{*}{\shortstack[l]{\textbf{Static}\\\textbf{Dark}}} & \textbf{L} & \textbf{2.4} / 6.0 & \textbf{2.4} / 6.0 & 2.5 / 6.0 & 2.5 / \textbf{5.9} & 2.5 / 6.0 & 2.5 / 6.0 & 2.5 / 6.0 & 2.5 / 6.1 & 0.91 / 2.43 & \textbf{0.90} / 2.43 & 0.91 / 2.48 & 0.92 / 2.47 & 0.93 / 2.51 & 0.93 / 2.51 & 0.95 / 2.51 & 0.92 / \textbf{2.30} \\
      & \textbf{R} & 4.4 / 8.7 & 4.4 / 8.6 & 4.4 / 8.7 & 4.4 / \textbf{8.5} & 4.4 / 8.6 & 4.4 / \textbf{8.5} & 4.4 / \textbf{8.5} & \textbf{4.3} / 8.6 & 0.66 / 1.81 & \textbf{0.65} / 1.75 & 0.66 / 1.89 & 0.66 / 1.74 & 0.66 / 1.79 & 0.66 / 1.77 & 0.69 / 1.86 & 0.67 / \textbf{1.56} \\
    \midrule
    \multirow{2}{*}{\shortstack[l]{\textbf{Walk}\\\textbf{Dark}}} & \textbf{L} & 3.3 / 17.0 & 3.3 / 10.0 & 3.3 / 9.0 & 3.3 / 8.7 & \textbf{3.2} / \textbf{7.0} & \textbf{3.2} / \textbf{7.0} & \textbf{3.2} / \textbf{7.0} & \textbf{3.2} / 7.1 & 1.06 / 8.16 & 1.06 / 4.68 & 1.05 / 3.50 & 1.06 / 3.43 & 1.03 / 2.54 & 1.03 / 2.54 & 1.03 / 2.57 & \textbf{1.01} / \textbf{2.31} \\
      & \textbf{R} & 4.3 / 19.6 & 4.4 / 124.3 & 4.3 / 28.1 & 4.4 / 52.3 & \textbf{4.2} / 11.1 & \textbf{4.2} / \textbf{9.9} & \textbf{4.2} / 10.0 & \textbf{4.2} / 10.8 & 0.98 / 7.00 & 0.99 / 20.83 & 0.99 / 15.42 & 0.99 / 13.43 & 0.97 / 2.91 & 0.96 / 2.52 & 0.99 / 2.66 & \textbf{0.95} / \textbf{2.26} \\
    \midrule
    \multirow{2}{*}{\shortstack[l]{\textbf{Static}\\\textbf{Easy}}} & \textbf{L} & 3.7 / 1126.3 & 3.6 / 218.6 & 3.4 / 211.4 & 3.4 / 211.1 & 3.4 / 211.0 & 3.4 / 190.6 & 3.4 / 190.7 & \textbf{3.2} / \textbf{7.4} & 1.06 / 138.05 & 1.00 / 49.06 & 0.98 / 29.58 & 0.98 / 22.90 & 0.99 / 22.97 & 0.96 / 17.31 & 0.99 / 17.21 & \textbf{0.92} / \textbf{2.27} \\
      & \textbf{R} & 5.9 / 1065.4 & 5.5 / 314.8 & 5.5 / 214.7 & 5.4 / 220.5 & 5.5 / 220.3 & 5.4 / 17.1 & 5.4 / 17.4 & \textbf{5.2} / \textbf{11.8} & 1.11 / 149.36 & 0.98 / 69.58 & 0.96 / 30.73 & 0.95 / 26.68 & 0.96 / 26.67 & 0.93 / 5.47 & 0.97 / 5.82 & \textbf{0.90} / \textbf{2.27} \\
    \midrule
    \multirow{2}{*}{\shortstack[l]{\textbf{Walk}\\\textbf{Easy}}} & \textbf{L} & 3.9 / 661.0 & \textbf{3.7} / 15.5 & 3.8 / 20.6 & \textbf{3.7} / 12.3 & \textbf{3.7} / 12.7 & \textbf{3.7} / 12.2 & 3.8 / 12.1 & \textbf{3.7} / \textbf{11.4} & 1.10 / 111.72 & 1.07 / 3.69 & 1.10 / 5.72 & 1.08 / 3.12 & 1.08 / 3.27 & 1.08 / 3.17 & 1.10 / 3.23 & \textbf{1.00} / \textbf{2.47} \\
      & \textbf{R} & 5.0 / 848.2 & 4.8 / 17.4 & 4.9 / 27.7 & 4.8 / 13.6 & 4.8 / 13.7 & 4.8 / 13.4 & \textbf{4.7} / 13.4 & \textbf{4.7} / \textbf{13.2} & 1.20 / 127.27 & 1.14 / 5.15 & 1.17 / 15.33 & 1.15 / 3.27 & 1.15 / 3.37 & 1.15 / 3.23 & 1.17 / 3.27 & \textbf{1.09} / \textbf{2.47} \\
    \midrule
    \multirow{2}{*}{\shortstack[l]{\textbf{Static}\\\textbf{Medium}}} & \textbf{L} & 3.9 / 1347.7 & 3.3 / 24.4 & 3.7 / 675.1 & 3.3 / 15.0 & 3.3 / 13.4 & 3.3 / 13.8 & 3.3 / 43.4 & \textbf{3.2} / \textbf{8.5} & 1.46 / 152.49 & 1.22 / 12.99 & 1.37 / 112.20 & 1.23 / 7.91 & 1.23 / 7.34 & 1.23 / 7.42 & 1.25 / 24.92 & \textbf{1.18} / \textbf{2.66} \\
      & \textbf{R} & 5.5 / 1136.6 & 4.7 / 49.2 & 5.1 / 656.4 & 4.6 / 23.8 & 4.6 / 23.7 & 4.6 / 17.2 & 4.6 / 32.3 & \textbf{4.5} / \textbf{10.1} & 1.11 / 149.19 & 0.92 / 26.04 & 1.01 / 113.78 & \textbf{0.89} / 12.75 & \textbf{0.89} / 12.60 & \textbf{0.89} / 7.54 & 0.91 / 12.74 & 0.91 / \textbf{2.12} \\
    \midrule
    \multirow{2}{*}{\shortstack[l]{\textbf{Walk}\\\textbf{Medium}}} & \textbf{L} & 5.6 / 1255.4 & 4.7 / 151.0 & 4.8 / 434.6 & 4.7 / 383.5 & 4.7 / 374.6 & \textbf{4.5} / 16.1 & \textbf{4.5} / 15.7 & \textbf{4.5} / \textbf{11.7} & 1.46 / 153.26 & 1.22 / 60.73 & 1.27 / 87.10 & 1.23 / 85.77 & 1.24 / 83.06 & 1.17 / 5.66 & 1.19 / 5.54 & \textbf{1.11} / \textbf{2.49} \\
      & \textbf{R} & 6.9 / 1121.3 & 5.7 / 76.0 & 5.9 / 225.9 & 5.4 / 58.6 & 5.4 / 56.5 & \textbf{5.2} / 14.2 & \textbf{5.2} / 14.2 & 5.3 / \textbf{13.9} & 1.48 / 153.75 & 1.18 / 31.49 & 1.25 / 91.90 & 1.14 / 22.22 & 1.14 / 21.49 & \textbf{1.09} / 3.89 & 1.10 / 3.79 & 1.13 / \textbf{2.51} \\
    \midrule
    \multirow{2}{*}{\shortstack[l]{\textbf{Static}\\\textbf{Hard}}} & \textbf{L} & 6.3 / 1373.0 & 4.6 / 801.2 & 4.9 / 746.2 & 4.1 / 576.8 & 4.2 / 581.2 & \textbf{3.7} / 16.3 & \textbf{3.7} / 15.2 & 4.0 / \textbf{10.8} & 2.10 / 162.07 & 1.47 / 129.27 & 1.61 / 130.56 & 1.35 / 102.73 & 1.36 / 102.90 & \textbf{1.22} / 9.51 & \textbf{1.22} / 7.37 & 1.26 / \textbf{3.02} \\
      & \textbf{R} & 8.8 / 1100.5 & 6.3 / 777.4 & 6.4 / 732.5 & 5.7 / 638.4 & 5.8 / 638.2 & \textbf{5.1} / 20.6 & \textbf{5.1} / 17.2 & 5.5 / \textbf{14.0} & 2.11 / 165.76 & 1.38 / 136.57 & 1.42 / 136.52 & 1.24 / 117.13 & 1.24 / 116.65 & \textbf{1.08} / 10.19 & 1.10 / 9.14 & 1.20 / \textbf{2.99} \\
    \midrule
    \multirow{2}{*}{\shortstack[l]{\textbf{Walk}\\\textbf{Hard}}} & \textbf{L} & 12.8 / 1562.4 & 5.8 / 841.7 & 5.9 / 721.5 & 5.1 / 743.0 & 5.1 / 682.0 & \textbf{4.8} / 313.4 & \textbf{4.8} / 95.5 & 5.0 / \textbf{16.1} & 5.11 / 167.93 & 1.68 / 146.64 & 1.79 / 136.77 & 1.55 / 125.90 & 1.55 / 121.68 & 1.44 / 66.98 & 1.44 / 45.37 & \textbf{1.37} / \textbf{3.49} \\
      & \textbf{R} & 53.9 / 1437.7 & 8.4 / 883.9 & 8.5 / 580.8 & 7.2 / 274.9 & 7.3 / 309.3 & \textbf{6.7} / 141.7 & \textbf{6.7} / 116.6 & 7.4 / \textbf{22.9} & 19.75 / 170.34 & 1.90 / 139.37 & 2.06 / 121.45 & 1.62 / 123.40 & 1.63 / 125.53 & 1.54 / 52.12 & 1.54 / 44.39 & \textbf{1.52} / \textbf{4.84} \\
    \midrule
    \rowcolor[gray]{0.92}\textbf{Mean} &  & 8.5 / 880.4 & 4.7 / 270.0 & 4.8 / 331.2 & 4.5 / 202.9 & 4.5 / 198.1 & \textbf{4.3} / 51.1 & \textbf{4.3} / 38.4 & 4.4 / \textbf{11.5} & 2.67 / 113.79 & 1.17 / 52.52 & 1.23 / 64.68 & 1.13 / 42.18 & 1.13 / 41.08 & 1.08 / 12.61 & 1.10 / 12.02 & \textbf{1.07} / \textbf{2.63} \\
    \rowcolor[gray]{0.92}\textbf{W. Mean} &  & 7.8 / 849.8 & 4.6 / 238.2 & 4.7 / 310.3 & 4.4 / 182.8 & 4.4 / 178.0 & \textbf{4.3} / 46.7 & \textbf{4.3} / 37.0 & \textbf{4.3} / \textbf{11.3} & 2.39 / 110.42 & 1.15 / 47.63 & 1.20 / 60.82 & 1.11 / 37.87 & 1.11 / 36.73 & 1.07 / 11.27 & 1.09 / 11.13 & \textbf{1.05} / \textbf{2.57} \\
    \bottomrule
  \end{tabular}%
}
\\
\scriptsize
\textit{%
$^*$~Blob refinement is retained for bright backgrounds. In the example outside the dataset in \cref{fig:blob-detection}, the second pass retains six LEDs instead of two. See also \Cref{tab:ablation-metrics}.\\
\textbf{L/R}~Left/right controller\quad
\textbf{W. Mean}~Column average weighted by sequence frame count\quad
\textbf{Mean}~Unweighted column average\quad
}
\end{table*}

\begin{table}[!htb]
    \centering
    \footnotesize
    \caption{\textbf{Ablation improvements}. Each ablation step (\Cref{tab:ablation,tab:ablation-compact}) shows the improvement provided on some of its target metrics. Metrics are aggregated over all sequences and controllers. Blob refinement is measured on the camera images searched without a predicted pose.}
    \label{tab:ablation-metrics}
    \setlength{\tabcolsep}{4pt}
\resizebox{\columnwidth}{!}{%
  \begin{tabular}{ll|>{\color[HTML]{7A3030}}c@{\hspace{3pt}{\color{gray}$\rightarrow$}\hspace{3pt}}>{\color[HTML]{2E6B3A}\bfseries}c}
    \toprule
    \textbf{Step} & \textbf{Metric} & \textbf{Before} & \textbf{After} \\
    \midrule
    \textbf{Baseline} & Frames with a pose [\%] & -- & 87.0 \\
     & Outliers [\%] & -- & 21.4 \\
    \midrule
    \textbf{+ False-blob rejection} & Detected blobs per image without match & 4.3 & 2.5 \\
     & Outliers [\%] & 21.4 & 10.7 \\
    \midrule
    \textbf{+ Blob refinement} & LED detection recall [\%] & 63.5 & 66.5 \\
    \midrule
    \textbf{+ Pose validation} & Outliers [\%] & 12.8 & 7.8 \\
    \midrule
    \textbf{+ Constrained search} & Inlier recall of few-LED frames [\%] & 15.2 & 20.4 \\
    \midrule
    \textbf{+ Outlier rejection} & Outliers [\%] & 7.5 & 4.6 \\
     & Poses $>$100\,mm off [\%] & 4.16 & 2.43 \\
    \midrule
    \textbf{+ Multi-camera} & Contradictory camera poses resolved [\%] & 63.2 & 64.9 \\
    \midrule
    \textbf{+ IMU aid} & Frames with a pose [\%] & 77.2 & 82.3 \\
     & Outliers [\%] & 4.6 & 1.5 \\
     & Poses $>$100\,mm off [\%] & 2.43 & 0.01 \\
    \bottomrule
  \end{tabular}%
}
\\
\scriptsize
\textit{%
  \textbf{Outliers}~poses above 20\,mm or 5$^\circ$ error.\quad
  \textbf{Inlier recall of few-LED frames}~share of trackable frames (\cref{tab:visibility}) with 2--6 visible LEDs and a non-outlier pose.\quad
  \textbf{Contradictory camera poses resolved}~share of frames where two cameras' own poses differ by more than 20\,mm or 5$^\circ$ whose final pose is not an outlier.%
}
\end{table}

\Cref{tab:ablation-metrics} measures the behavior targeted by each component group. Vision-history rejection reduces the share of returned poses with position error above 100\,mm from 4.16\% to 2.43\%, and the final IMU-aid step brings it to 0.01\%. Across the vision-only steps, the share of frames with a returned pose falls from 87.0\% to 77.2\% as incorrect poses are removed. IMU aid raises this availability to 82.3\% while reducing the wrong-pose share from 4.6\% to 1.5\%. These availability figures include predicted poses and use all frames with valid ground truth, unlike the vision-only recall of \cref{tab:visibility}.

False-blob rejection reduces unmatched blobs per image from 4.3 to 2.5. Blob refinement increases the share of visible LEDs detected by 3.0 percentage points. Constrained search raises correct-pose recall from 15.2\% to 20.4\% on trackable frames with 2--6 theoretically visible LEDs in the best camera. Multi-camera refinement raises the share of camera-conflict frames resolved with a correct pose from 63.2\% to 64.9\%.

\subsection{SLAM-based tracking error}
\label{supp:accuracy-abs}

\Cref{tab:accuracy-abs} evaluates controller poses in the room frame using headset motion from RootSLAM~\cite{santucciRootSLAMSquareRoot2026b}, a visual-inertial SLAM system with loop closure built on Basalt~\cite{usenkoBasaltVisualInertialMapping2020}. RootSLAM runs on the same four headset cameras and IMU with our calibration. For evaluation, a headset-fitted yaw and translation align all devices to the mocap room frame. ATE additionally uses a separate $SE(3)$ alignment for each trajectory.
\begin{table*}[t]
    \centering
    \footnotesize
    \caption{\textbf{SLAM-based absolute evaluation}. Absolute accuracy degrades significantly when using a SLAM system \cite{santucciRootSLAMSquareRoot2026b}, with most of the degradation following the SLAM head pose error itself. Each metric is split into the left (L) and right (R) controller and the headset (H). ATE is $SE(3)$ aligned.}
    \label{tab:accuracy-abs}
    \setlength{\tabcolsep}{2.5pt}
\resizebox{\textwidth}{!}{%
  \begin{tabular}{l|>{\columncolor[gray]{0.92}}ccc|>{\columncolor[gray]{0.92}}ccc|>{\columncolor[gray]{0.92}}ccc|>{\columncolor[gray]{0.92}}ccc|>{\columncolor[gray]{0.92}}ccc|>{\columncolor[gray]{0.92}}ccc|>{\columncolor[gray]{0.92}}ccc|>{\columncolor[gray]{0.92}}ccc|>{\columncolor[gray]{0.92}}ccc}
    \toprule
    & \multicolumn{3}{c|}{\textbf{ATE [mm]}} & \multicolumn{12}{c|}{\textbf{Position Error [mm]}} & \multicolumn{12}{c}{\textbf{Orientation Error [$^\circ$]}} \\
    \cmidrule(lr){5-16} \cmidrule(lr){17-28}
     & \multicolumn{3}{c|}{} & \multicolumn{3}{c|}{\textbf{MAE}} & \multicolumn{3}{c|}{$\boldsymbol{P_{50}}$} & \multicolumn{3}{c|}{$\boldsymbol{P_{95}}$} & \multicolumn{3}{c|}{\textbf{Outl.}} & \multicolumn{3}{c|}{\textbf{MAE}} & \multicolumn{3}{c|}{$\boldsymbol{P_{50}}$} & \multicolumn{3}{c|}{$\boldsymbol{P_{95}}$} & \multicolumn{3}{c}{\textbf{Outl.}} \\
    \textbf{Dataset} & \textbf{H} & \textbf{L} & \textbf{R} & \textbf{H} & \textbf{L} & \textbf{R} & \textbf{H} & \textbf{L} & \textbf{R} & \textbf{H} & \textbf{L} & \textbf{R} & \textbf{H} & \textbf{L} & \textbf{R} & \textbf{H} & \textbf{L} & \textbf{R} & \textbf{H} & \textbf{L} & \textbf{R} & \textbf{H} & \textbf{L} & \textbf{R} & \textbf{H} & \textbf{L} & \textbf{R} \\
    \midrule
    \textbf{Static Dark} & 39.5 & 41.1 & 38.7 & 35.7 & 35.4 & 34.7 & 32.9 & 33.3 & 33.5 & 90.6 & 87.2 & 64.5 & 76.5 & 73.5 & 74.3 & 0.62 & 1.07 & 0.93 & 0.62 & 0.92 & 0.85 & 0.94 & 2.25 & 1.77 & 0.0 & 0.3 & 0.0 \\
    \textbf{Walk Dark} & 126.4 & 129.4 & 126.3 & 119.3 & 122.9 & 120.2 & 124.0 & 127.1 & 124.0 & 190.8 & 193.2 & 193.5 & 100.0 & 100.0 & 100.0 & 0.86 & 1.34 & 1.35 & 0.78 & 1.25 & 1.20 & 1.85 & 2.53 & 2.76 & 0.0 & 0.1 & 0.2 \\
    \textbf{Static Easy} & 7.8 & 8.7 & 9.5 & 6.4 & 7.2 & 8.5 & 5.4 & 6.1 & 7.2 & 16.1 & 17.5 & 18.3 & 1.5 & 2.6 & 4.5 & 0.57 & 1.05 & 1.07 & 0.54 & 0.93 & 0.95 & 0.90 & 2.12 & 2.15 & 0.1 & 0.1 & 0.2 \\
    \textbf{Walk Easy} & 148.1 & 156.4 & 151.9 & 143.7 & 148.7 & 147.5 & 153.2 & 160.2 & 155.3 & 235.5 & 241.4 & 242.9 & 100.0 & 100.0 & 100.0 & 1.01 & 1.46 & 1.45 & 0.90 & 1.30 & 1.29 & 2.02 & 2.91 & 2.90 & 0.0 & 0.5 & 0.5 \\
    \textbf{Static Medium} & 25.5 & 24.6 & 25.5 & 18.8 & 18.4 & 18.7 & 11.9 & 11.7 & 11.7 & 59.1 & 55.2 & 59.4 & 33.0 & 33.3 & 33.3 & 0.54 & 1.29 & 1.11 & 0.51 & 1.13 & 0.99 & 0.91 & 2.54 & 2.25 & 0.0 & 0.3 & 0.1 \\
    \textbf{Walk Medium} & 777.0 & 779.3 & 782.1 & 776.9 & 779.4 & 783.6 & 784.8 & 782.3 & 798.3 & 927.6 & 968.8 & 956.5 & 100.0 & 100.0 & 100.0 & 2.24 & 2.42 & 2.50 & 1.74 & 2.07 & 2.18 & 4.81 & 5.09 & 5.15 & 2.6 & 5.5 & 6.1 \\
    \textbf{Static Hard} & 50.2 & 52.9 & 51.0 & 48.9 & 48.7 & 47.4 & 44.8 & 46.0 & 42.2 & 80.1 & 79.7 & 80.5 & 95.7 & 96.1 & 94.7 & 1.38 & 1.92 & 1.90 & 1.37 & 1.79 & 1.74 & 2.04 & 3.54 & 3.58 & 0.0 & 1.0 & 1.3 \\
    \textbf{Walk Hard} & 458.9 & 469.3 & 483.3 & 375.5 & 380.4 & 390.8 & 257.4 & 259.2 & 259.3 & 1135.9 & 1139.7 & 1158.0 & 100.0 & 100.0 & 100.0 & 2.18 & 2.65 & 2.80 & 1.95 & 2.14 & 2.36 & 5.65 & 6.27 & 6.00 & 8.6 & 11.1 & 11.0 \\
    \midrule
    \textbf{Mean} & \textbf{204.2} & \multicolumn{2}{c}{\textbf{208.1}} & \textbf{190.6} & \multicolumn{2}{c}{\textbf{193.3}} & \textbf{176.8} & \multicolumn{2}{c}{\textbf{178.6}} & \textbf{342.0} & \multicolumn{2}{c}{\textbf{347.3}} & \textbf{75.8} & \multicolumn{2}{c}{\textbf{75.8}} & \textbf{1.17} & \multicolumn{2}{c}{\textbf{1.64}} & \textbf{1.05} & \multicolumn{2}{c}{\textbf{1.44}} & \textbf{2.39} & \multicolumn{2}{c}{\textbf{3.36}} & \textbf{1.4} & \multicolumn{2}{c}{\textbf{2.4}} \\
    \bottomrule
  \end{tabular}%
}
\\
\scriptsize
\vspace{0.5em}
\textit{%
\quad\textbf{H, L, R:}~headset~\cite{santucciRootSLAMSquareRoot2026b} (shaded), left controller, right controller poses against mocap ground truth
\quad\textbf{ATE, MAE, $\boldsymbol{P_k}$, Outl.:}~as in \cref{tab:accuracy}}
\end{table*}

The controller trajectories inherit the headset localization error. Their ATE is within 3\,mm of the headset ATE in static sequences and within 25\,mm in walking sequences (\cref{tab:accuracy-abs}). An accurate SLAM system would heavily improve the absolute trajectory errors. It is worth highlighting that the relative error to the headset will remain as accurate as our original evaluation. This degradation only occurs when evaluated in the mocap frame of reference. Furthermore, walking sequences show the biggest errors on head tracking, thus also on absolute controller tracking error.

\section{Method Details}
\label{supp:method-details}

This section expands the formulation, visibility model, and implementation details of \cref{sec:methodology}. \Cref{tab:blob-thresholds,tab:matching-thresholds} give the detection, matching, and pose-validation thresholds used across all sequences.

\subsection{Problem Formulation}
\label{supp:detail-subsec-problem}

With the notation of \cref{subsec:problem}, let $\sigma_c$ assign each blob of camera $c$ to at most one LED of $\mathcal{V}_c(T)$, the LEDs visible under $T$ (\cref{eq:visibility}), or to none ($\varnothing$), with no LED used twice. We seek
\begin{equation}
    \min_{T,\{\sigma_c\}} \sum_{c=1}^{C}\Big(\!\!\sum_{i:\,\sigma_c(i)\neq\varnothing}\!\!\! \rho\big(\lVert \pi_c(T\mathbf{x}_{\sigma_c(i)})-\mathbf{b}_i\rVert\big) + \lambda_\ell u^{\ell}_c + \lambda_b u^{b}_c\Big),
    \label{eq:joint}
\end{equation}
where $\rho$ is a robust loss and $u^{\ell}_c$ and $u^{b}_c$ count the visible LEDs and the blobs left unmatched. For a fixed assignment, \cref{eq:joint} is a PnP problem. Exhaustive hypothesize-and-verify would solve $\binom{N}{3}\binom{n}{3}3!$ P3P problems per camera and frame (\cref{subsec:bruteforce}).

\subsection{Visibility Model}
\label{supp:detail-subsec-visibility}

For camera $c$ with center $\mathbf{o}_c$ and a pose $T=(R,\mathbf{p})$, let $\mathbf{y}_j=R\mathbf{x}_j+\mathbf{p}$ and $\mathbf{d}_j=(\mathbf{o}_c-\mathbf{y}_j)/\lVert\mathbf{o}_c-\mathbf{y}_j\rVert$. The four conditions of \cref{subsec:visibility} make LED $j$ visible if
\begin{equation}
    \begin{aligned}
    v_c(j;T) ={}& \big[z_c(\mathbf{y}_j)>0\big]\,
    \big[(R\mathbf{n}_j)^{\!\top}\mathbf{d}_j>\cos\theta\big] \\
    &\cdot\big[\pi_c(\mathbf{y}_j)\in\Omega_c\big]\,
    \big[\overline{\mathbf{y}_j\mathbf{o}_c}\cap\mathcal{P}=\varnothing\big]
    \end{aligned}
    \label{eq:visibility}
\end{equation}
equals one. Here, $[\cdot]$ is one if the condition holds, $z_c$ is the depth, $\Omega_c$ is the valid image region, and $\mathcal{V}_c(T)=\{j: v_c(j;T)=1\}$ is the set of visible LEDs. The occluder $\mathcal{P}$ approximates the controller mesh with a frustum fitted to the wall of the LED ring, two boxes and two cylinders for the handle (\cref{fig:occlusion}), and the other controller's proxy when both are in view.

\begin{figure}[t]
    \centering
    \includegraphics[width=\columnwidth]{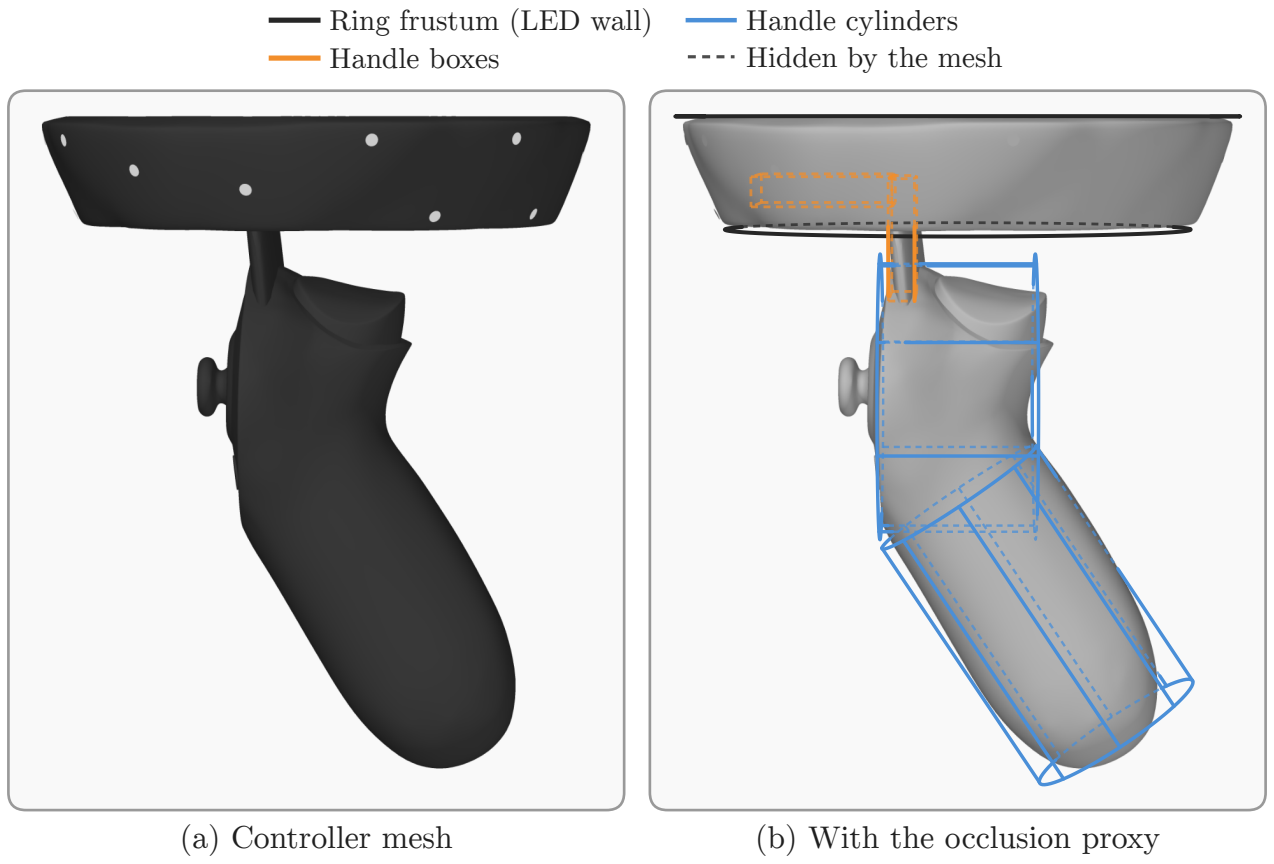}
    \caption{Occlusion proxy of the right controller. (a) The controller mesh. (b) The visibility check tests occlusion against a frustum fitted to the LED ring wall, two boxes and two cylinders for the handle. Dashed lines indicate parts behind the mesh.}
    \label{fig:occlusion}
\end{figure}

\subsection{Blob Detection}
\label{supp:detail-subsec-blob-detection}

\Cref{tab:blob-thresholds} lists the detection thresholds.

\noindent\textbf{Two-pass thresholding.} With $\bar I_k$ the mean intensity of the $k$-th blob kept by the first pass, the reference is $I_{\text{ref}}=Q_{0.25}(\{\bar I_k\})$, and the second pass uses a noise floor of $0.7\,I_{\text{ref}}$ and a required peak of $1.2\,I_{\text{ref}}$. It runs only if this floor is stricter than that of the first pass. Its thresholds are smoothed over frames without exceeding the current frame's values, and its blobs may not be larger than the largest blob of the first pass (\Cref{fig:blob-detection}).

\noindent\textbf{Motion-blur streaks.} The LED pulse is brightest at its start, so the detector retains the bright head of a streak and trims its dim tail before applying the shape filters (\Cref{fig:blob-features}).

\noindent\textbf{Static light sources.} Lamp detection uses the permissive first pass to retain dim fixture elements as context. Recognized fixtures are stored on a ceiling plane in room coordinates and masked in subsequent views, while regions around predicted LEDs remain available for tracking. While this distractor detection is room-specific, providing a more general way of detecting and pinning in 3D distractors like this would be valuable, but it is out of scope for this work.

\begin{table*}[t]
  \centering
  \small
  \caption{\textbf{Exact blob-detection thresholds} (\cref{subsec:blob-detection}), fitted empirically and fixed across all recordings.}
  \label{tab:blob-thresholds}
  \begin{tabular}{@{}>{\raggedright\arraybackslash}p{0.2\textwidth}>{\raggedright\arraybackslash}p{0.25\textwidth}>{\raggedright\arraybackslash}p{\dimexpr0.55\textwidth-4\tabcolsep\relax}@{}}
  \toprule
  Threshold                 & Value                                & What it does                                        \\
  \midrule
  Noise floor               & $6$                                  & seeds a connected pixel group                       \\
  Required peak             & $\geq 2\times$ floor                 & group must contain one pixel this bright to be kept \\
  Area bounds               & $2$--$500\,\mathrm{px}^2$            & rejects groups too small or too large for an LED    \\
  Merge-split peak distance & $4\,\mathrm{px}$                     & min. separation between two peaks to split a blob   \\
  Merge-split saddle ratio  & $0.6\times$ lower peak               & saddle must drop below this to allow a split        \\
  Circularity floor         & $0.4$                                & $4\pi A / P^2$ floor, rejects elongated shapes      \\
  Streak elongation range   & $[2.0, 4.5]$                         & triggers the motion-blur head trim                  \\
  Two-pass reference        & $P_{25}$ of pass-1 mean intensity & per-frame brightness reference                      \\
  Two-pass thresholds       & $0.7\times$ / $1.2\times$ reference  & pass-2 min. / required thresholds                   \\
  \bottomrule
\end{tabular}  
\end{table*}

\begin{table}[t]
    \centering
    \small
    \caption{\textbf{Matching and pose-validation thresholds}, fixed across all sequences. The depth threshold is the estimated standard deviation along the viewing ray under 1\,px observation noise.}
    \label{tab:matching-thresholds}
    \begin{tabular}{@{}lr@{}}
    \toprule
    Setting & Value \\
    \midrule
    Emission half-angle, initial / refined & $75^\circ/90^\circ$ \\
    Fourth-point verification & $2.5$\,px \\
    Initial Hungarian pair distance & $5$\,px \\
    RANSAC inlier distance & $2.5$\,px \\
    Accepted mean reprojection error & $\leq1.5$\,px \\
    Normal / minimum acquisition inliers & $5/4$ \\
    Normal weighted coverage $F_1$ & $\geq0.6$ \\
    Four-inlier LED recall / blob precision & $\geq0.9/0.8$ \\
    Strong-candidate inliers / mean error & $\geq6/\leq0.5$\,px \\
    Proximity radius, base & $5$\,px \\
    Proximity visibility-score floor & $0.9$ \\
    Proximity hypothesis budget & $32$ \\
    Constrained-search pair error & $2.5$\,px \\
    Constrained leave-one-out error & $5$\,px \\
    Depth uncertainty for free translation & $15$\,mm \\
    \bottomrule
\end{tabular}
\end{table}

\subsection{Hypothesis Search without a Prior}
\label{supp:detail-subsec-bruteforce}

\noindent\textbf{Candidate graphs.} For each anchor LED, two of its $L$ nearest neighbors among the LEDs with a compatible emission direction complete the triple, and the next nearest form its verification set. At run time, each blob's $B$ nearest blobs play the same roles. Seen edge-on, the two rows of the ring appear interleaved although their LEDs are not neighbors on the object, so the second graph pairs each anchor's nearest LEDs in its own row with the most aligned ones of the other row.

\noindent\textbf{Verification.} The second check of \cref{subsec:bruteforce} requires an LED of the anchor's verification set to project close to a blob of the anchor blob's verification set (\cref{fig:hypothesis}), which a correct hypothesis predicts and a wrong one rarely does.

\noindent\textbf{Assignment.} The visible LEDs $\mathcal{V}=\mathcal{V}_c(T)$ and the blobs are paired by
\begin{equation}
    M^\star = \operatorname*{arg\,min}_{M} \sum_{(i,j)\in M} \big\lVert \mathbf{b}_i-\pi_c(T\mathbf{x}_j)\big\rVert
    \label{eq:hungarian}
\end{equation}
over sets $M$ of $\min(n,\lvert\mathcal{V}\rvert)$ blob--LED pairs that use each blob and each LED at most once, solved with the Hungarian method~\cite{kuhnHungarianMethodAssignment1955}. Pairs farther apart than a threshold are then dropped, so that a blob from a lamp or a reflection stays unassigned.

\subsection{Tracking with a Prior}
\label{supp:detail-subsec-proximity}

\noindent\textbf{Proximity matching} (\cref{fig:radius}). An assignment $a$ of the contested LEDs, which may leave an LED unmatched rather than force it onto a wrong blob, is scored after refining $\hat T$ with PnP on the locked and assigned pairs,
\begin{equation}
    s(a) = \bar e\big(T_a\big) + \lambda_u\sum_{k=0}^{m(a)-1}\gamma^k,
    \label{eq:proximity}
\end{equation}
where $\bar e$ is the mean reprojection error and $m(a)$ counts additional unmatched contested LEDs beyond unavoidable missing matches. Their penalties grow geometrically, with $\lambda_u=0.4$\,px and $\gamma=1.5$.

\noindent\textbf{Constrained search} (\cref{eq:constrained}) pools sparse observations across cameras using the predicted rotation. It retains the predicted depth when depth is poorly constrained and rejects inconsistent correspondences using reprojection and leave-one-out checks.

\begin{figure}[t]
    \centering
    \includegraphics[width=\columnwidth]{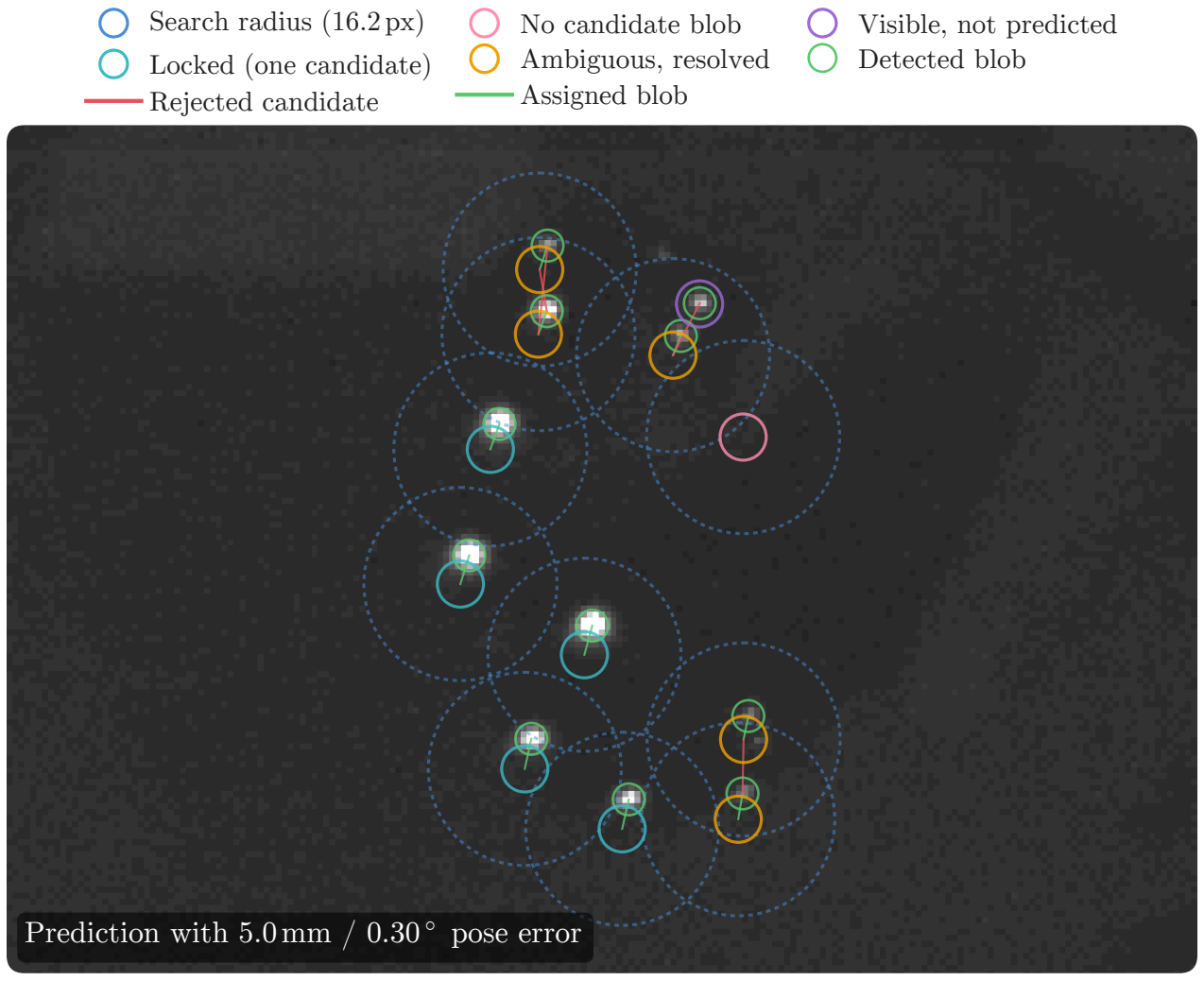}
    \caption{\textbf{Proximity matching} on one frame of Walk Medium (right controller), with a predicted pose 5\,mm and 0.3$^\circ$ from the solved one. Each predicted LED collects the \textcolor[HTML]{3AA655}{detected blobs} inside its \textcolor[HTML]{4A8FD8}{search radius}. LEDs with a \textcolor[HTML]{2A9DA8}{single candidate} are assigned directly, those with \textcolor[HTML]{F0A202}{several or shared candidates} are resolved by the search, and \textcolor[HTML]{E8678F}{one has no blob} in its radius. A \textcolor[HTML]{9B6BD6}{visible LED} that was not predicted visible is not searched for.}
    \label{fig:radius}
\end{figure}

\begin{figure}[t]
    \centering
    \includegraphics[width=\columnwidth]{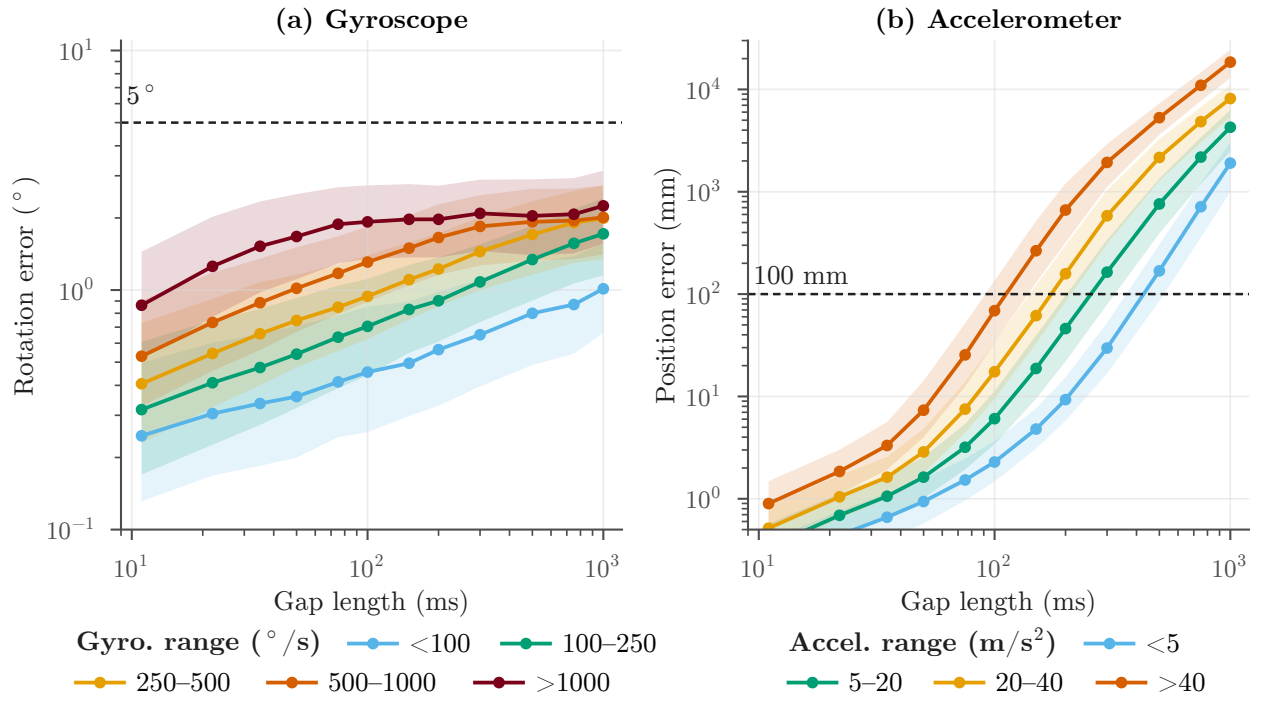}
    \caption{Drift of IMU dead reckoning against motion capture, initialized from ground truth every 0.1\,s in all sequences (214,880 samples). Curves show the median and interquartile range by gap length and peak motion within the gap. (a) Gyroscope rotation error stays within a few degrees up to 1\,s. (b) Accelerometer position error grows rapidly and depends strongly on motion. Initialization from ground truth isolates integration drift from errors in the live predictor's initial state.}
    \label{fig:imu-drift}
\end{figure}

\subsection{Validation and Multi-Camera Fusion}
\label{supp:detail-subsec-validation}

The coverage of \cref{subsec:validation} is
\begin{equation}
    \text{cov} = \frac{2PR}{P+R},\quad
    R = \frac{\sum_{j\in\mathcal{V}_m} w_j}{\sum_{j\in\mathcal{V}} w_j},\quad
    P = \frac{\sum_{i\in\mathcal{B}_m} w_i}{\sum_{i\in\mathcal{B}_c} w_i},
    \label{eq:coverage}
\end{equation}
where $\mathcal{V}_m\subseteq\mathcal{V}$ and $\mathcal{B}_m\subseteq\mathcal{B}_c$ are the matched LEDs and blobs, $w_j$ down-weights LEDs seen at grazing angles and $w_i$ blobs near the image border. A pose is \emph{strong} if its mean reprojection error is at most 0.5\,px, it has at least six inliers in its own camera and its coverage is at least 0.6. The redundancy term of the confidence $\kappa_c$ grows with the inliers beyond the minimal three, because a fit without redundant points cannot reveal a wrong correspondence.

\subsection{An IMU on the Tracked Object}
\label{supp:detail-subsec-imu-fusion}

The orientation is propagated from the last accepted pose $R_0$ by trapezoidal integration of the gyroscope samples $\boldsymbol{\omega}_k$ at times $\tau_k$,
\begin{equation}
    \hat R(t) = R_0\prod_{k}\operatorname{Exp}\!\Big(\tfrac{1}{2}(\boldsymbol{\omega}_k+\boldsymbol{\omega}_{k+1})\,\Delta\tau_k\Big),
    \label{eq:gyro}
\end{equation}
with $\operatorname{Exp}$ the exponential map of $SO(3)$ and $\Delta\tau_k=\tau_{k+1}-\tau_k$, before the headset motion is accounted for (\cref{subsec:imu-fusion}). \Cref{fig:imu-drift} shows the drift of IMU-only prediction against motion capture, which motivates the prediction limits of \cref{subsec:imu-fusion}, and \cref{tab:ablation-metrics} the effect of the IMU aid on wrong poses.

\noindent\textbf{Prediction limits.} Motion checks reject vision candidates that disagree with the inertial prediction. Prediction is reported only during short gaps, with its duration reduced during rapid motion to limit drift (\cref{fig:imu-drift}). The base position bound uses $c_0=0$, $k_v=0.0224$\,s, and $v_{\max}=7.5$\,m/s. \Cref{subsec:imu-fusion} describes the gyro-dependent rotation bound and separate position and rotation budgets.

\begin{figure*}[p]
    \centering
    \includegraphics[width=0.87\textwidth]{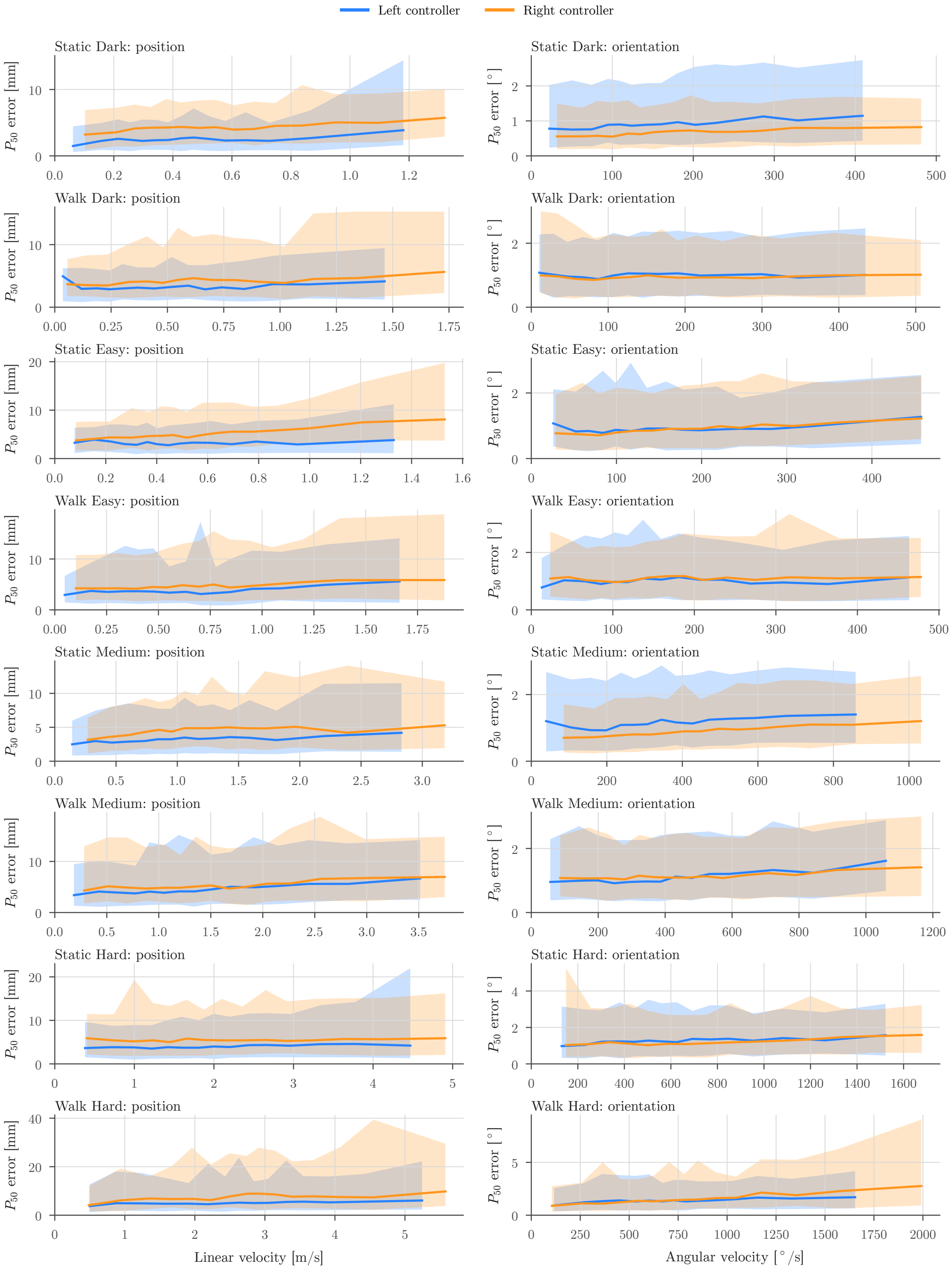}
    \caption{Tracking error against controller speed for each sequence. Position (left) and orientation (right) errors are shown against linear and angular speed respectively. Curves show the median error per speed bin, and shaded bands span $P_5$--$P_{95}$. Speed is computed from the ground-truth controller pose in the headset IMU frame with valid estimates. While increases in speed affect variance of the error, Atosek keeps it reasonably constrained.}
    \label{fig:velocity}
\end{figure*}

\begin{figure*}[p]
    \centering
    \includegraphics[width=0.87\textwidth]{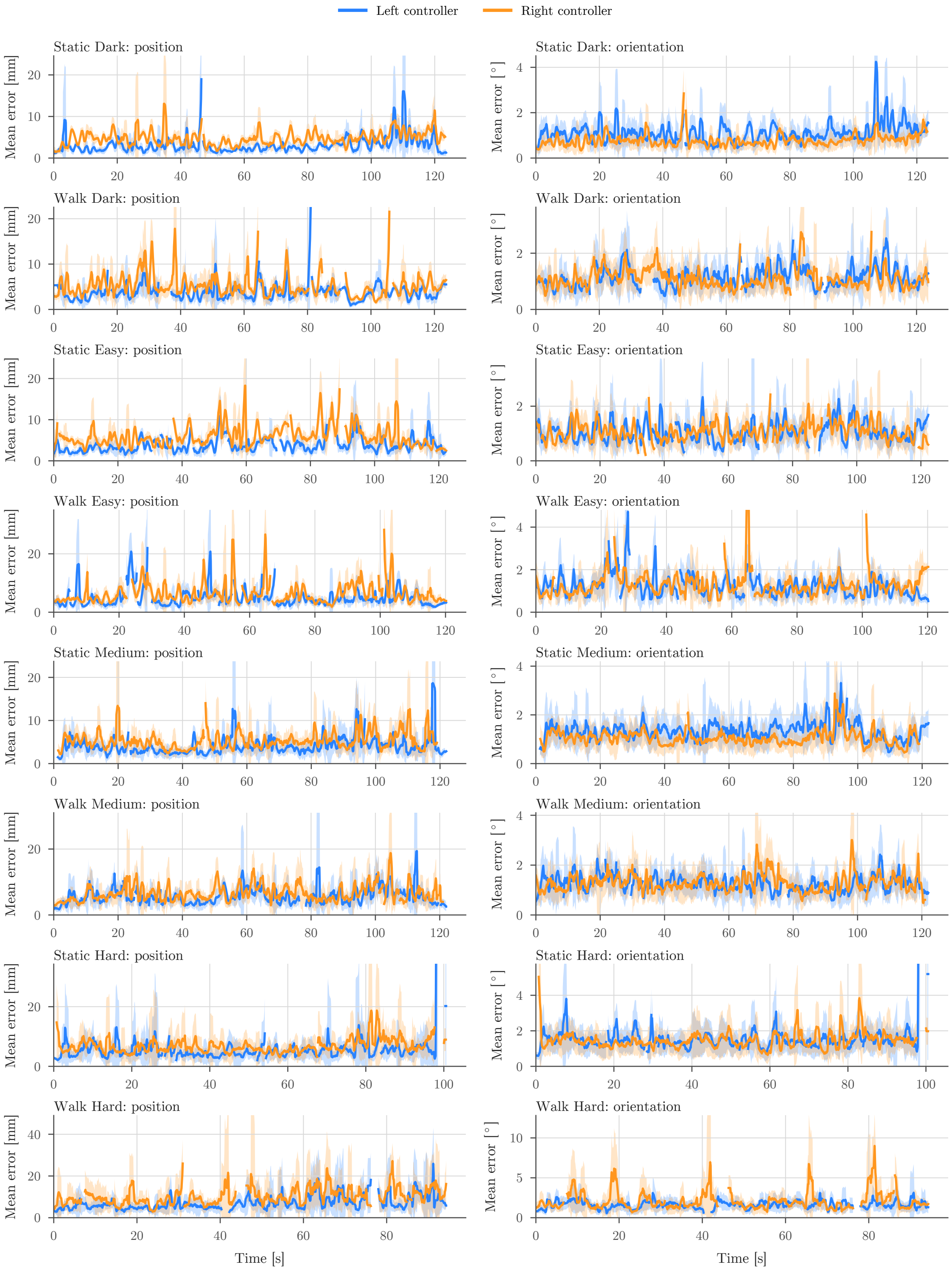}
    \caption{Tracking error over time for each sequence, with position error on the left and orientation error on the right. Position and orientation curves show a centred 1\,s moving average. Shaded bands span one standard deviation around each curve. Windows with fewer than 10 valid estimates are shown as gaps. This plot shows the behavior of the error over time per dataset, with error peaks on challenging regions and an error below 20\,mm and 2$^\circ$ for most sequence segments.}
    \label{fig:error-time}
\end{figure*}

\fi %

\immediate\closein\imgstream

\end{document}